\documentclass[10pt,twocolumn,letterpaper]{article}

\usepackage[pagenumbers]{utils/cvpr} 

\usepackage{amsthm}
\newtheorem{proposition}{Proposition}

\usepackage{url}
\usepackage{xspace}
\usepackage{wrapfig}

\usepackage{algorithm}
\usepackage{algpseudocode}
\usepackage{amssymb}
\usepackage{booktabs}
\usepackage{multirow}
\usepackage{float}

\definecolor{RepairOne}{HTML}{70405F}
\definecolor{RepairTwo}{HTML}{89465C}
\definecolor{RepairThree}{HTML}{A65353}
\definecolor{RepairFour}{HTML}{B9634B}
\definecolor{RepairFive}{HTML}{C17A4D}
\definecolor{RepairSix}{HTML}{A98550}

\newcommand{\modelname}{%
    \textcolor{RepairOne}{R}%
    \textcolor{RepairTwo}{e}%
    \textcolor{RepairThree}{P}%
    \textcolor{RepairFour}{a}%
    \textcolor{RepairFive}{i}%
    \textcolor{RepairSix}{r}\xspace
}
\usepackage{xcolor}

\definecolor{tocblue}{RGB}{74,125,196}

\newcommand{\appsecitem}[2]{%
  \vspace{0.8em}
  \noindent
  {\color{tocblue}\bfseries\large #2}
  \hfill
  {\bfseries\large \pageref{#1}}
  \par
}

\newcommand{\appsubsecitem}[2]{%
  \vspace{0.2em}
  \noindent
  \hspace*{2em}
  {\color{tocblue}\normalsize \ref{#1}\ #2}
  \tocdots
  {\normalsize \pageref{#1}}
  \par
}

\newcommand{\tocdots}{%
  \nobreak\leaders\hbox to 0.6em{\hss.\hss}\hfill\nobreak
}

\definecolor{cvprblue}{rgb}{0.21,0.49,0.74}
\usepackage[pagebackref,breaklinks,colorlinks,allcolors=cvprblue]{hyperref}

\def\confName{CVPR}
\def\confYear{2027}

\title{%
    \resizebox{\textwidth}{!}{%
        \raisebox{-0.2\height}{%
            \includegraphics[height=0.80cm]{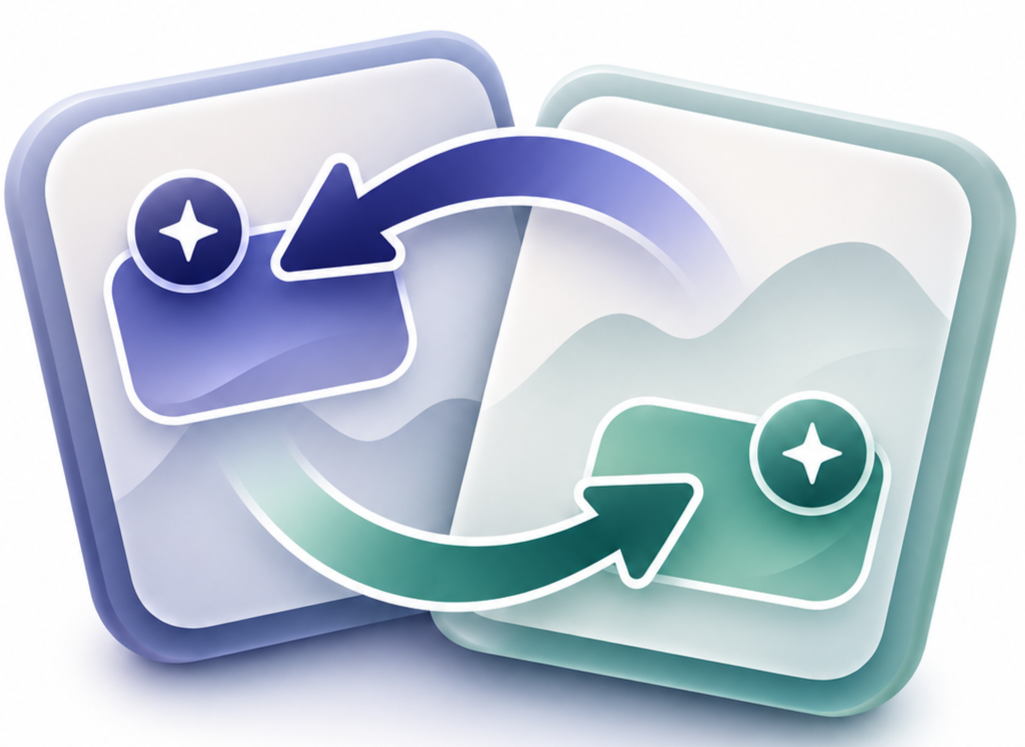}%
        }
        \modelname: Mining Multi-Directional Regional Preferences from Imperfect Pairs
    }%
}

\author{
\textbf{Junchao Yi} $^1$$^*$,~
\textbf{Rui Zhao} $^3$$^*$,~
\textbf{Fengda Zhang} $^4$,~
\textbf{Jiachun Pan} $^3$,~
\textbf{Kehan Li} $^6$,
\\
\textbf{Tingrui Han} $^6$,~
\textbf{Ping Hu} $^1$,~
\textbf{Xiaofeng Zhu} $^5$$^\dagger$,~
\textbf{Weijia Wu} $^3$$^\dagger$,~
\textbf{Alex Jinpeng Wang} $^2$$^\dagger$
\\
$^1$ University of Electronic Science and Technology of China
$^2$ Central South University
\\
$^3$ National University of Singapore
$^4$ Nanyang Technological University
$^5$ Hainan University
$^6$ Huawei
\\[3pt]
Homepage: \href{https://junc1i.github.io/RePair_page/}{\texttt{https://github.com/Junc1i/RePair\_page}}
}

\begin{document}

\twocolumn[{%
    \renewcommand\twocolumn[1][]{#1}%
    \maketitle
    \vspace{-8mm}
    \begingroup
    \centering
    \includegraphics[width=\textwidth]{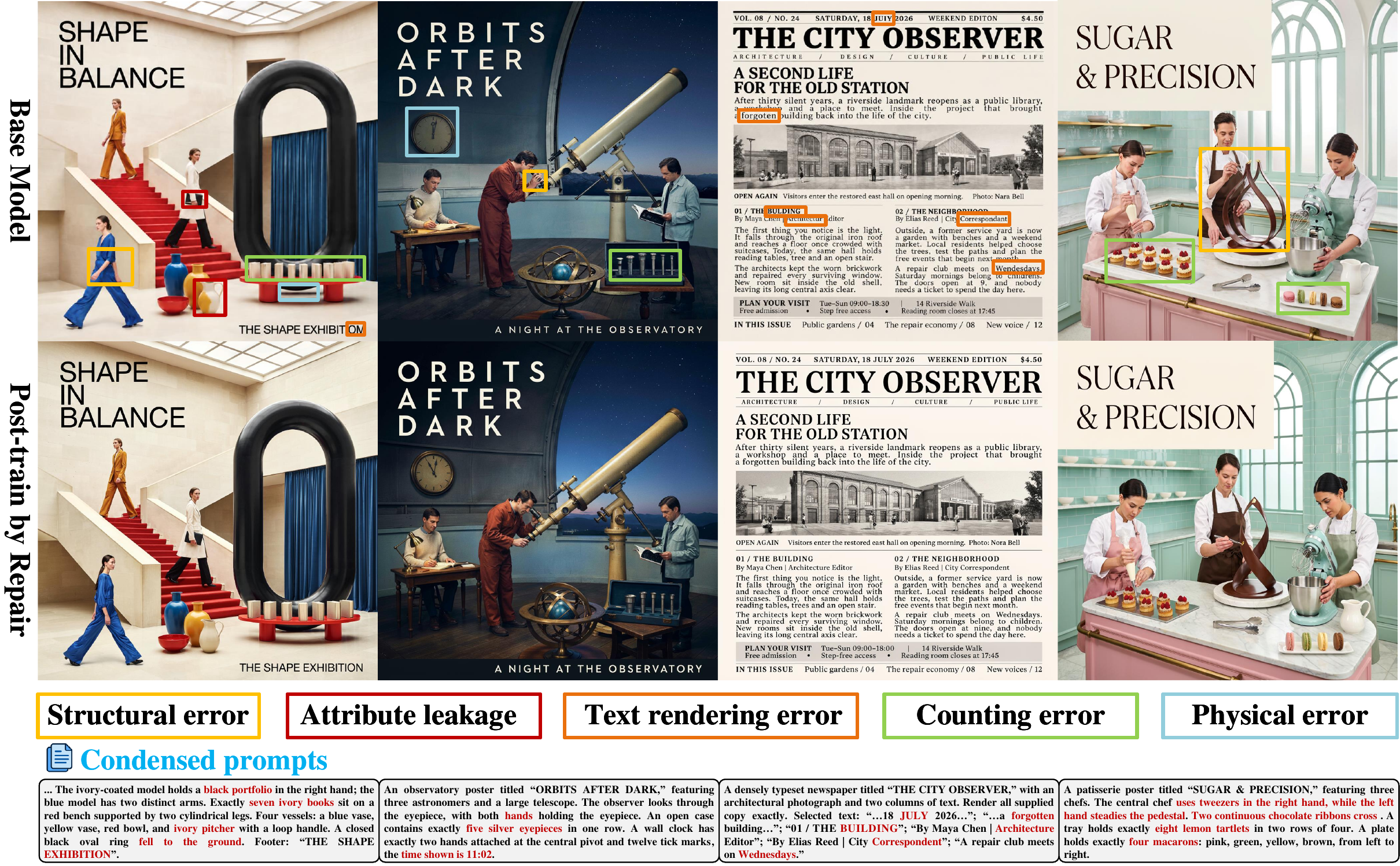}
    \captionof{figure}{
        \textbf{RePair improves fine-grained text-to-image alignment on Ideogram~4.}
        Compared with the base model, RePair leverages paired imperfect generations
        to correct diverse localized failures.
    }
    \label{fig:teaser}
    \par
\endgroup
    \vspace{6mm} 
}]

\let\thefootnote\relax\footnotetext{$^*$Equal contribution, $^\dagger$Corresponding author}

\begin{abstract}
Post-training plays a crucial role in advancing generative models, yet acquiring reliable reward signals is costly and sparse.
Conventional approaches evaluate an entire image with a global reward, implicitly assuming that artifacts are evenly distributed. 
However, modern text-to-image models usually produce localized failures rather than global degradation.
To supervise local errors, recent preference construction heavily rely on manually designed contrasts, which inherently assume that all regional preferences point toward a target image, imposing a restriction we term the \emph{unidirectional preference constraint}. 
Instead, we explore a different source of supervision by leveraging the intrinsic stochasticity of text-to-image models, where local successes and failures are often mixed, formalizing this rich signal as \emph{multi-directional regional preferences}.
Building on this insight, we introduce \modelname, which transforms cross-generation variance into reliable regional supervision.
First, correlated sampling creates candidate images where global structures remain aligned while local differences are preserved.
Second, visual grounding directly mines verified regional preferences without requiring artificial editing. 
Finally, we optimize each regional relation independently using a signed, region-normalized objective, allowing a single image pair to simultaneously provide multiple preference directions. 
Extensive experiments on FLUX.2 and Ideogram 4 demonstrate that \modelname, trained on only 5K automatically mined pairs, achieves substantial improvements across compositional benchmarks.
\end{abstract}

\begin{figure*}[!t]
    \centering
    \includegraphics[width=\textwidth]{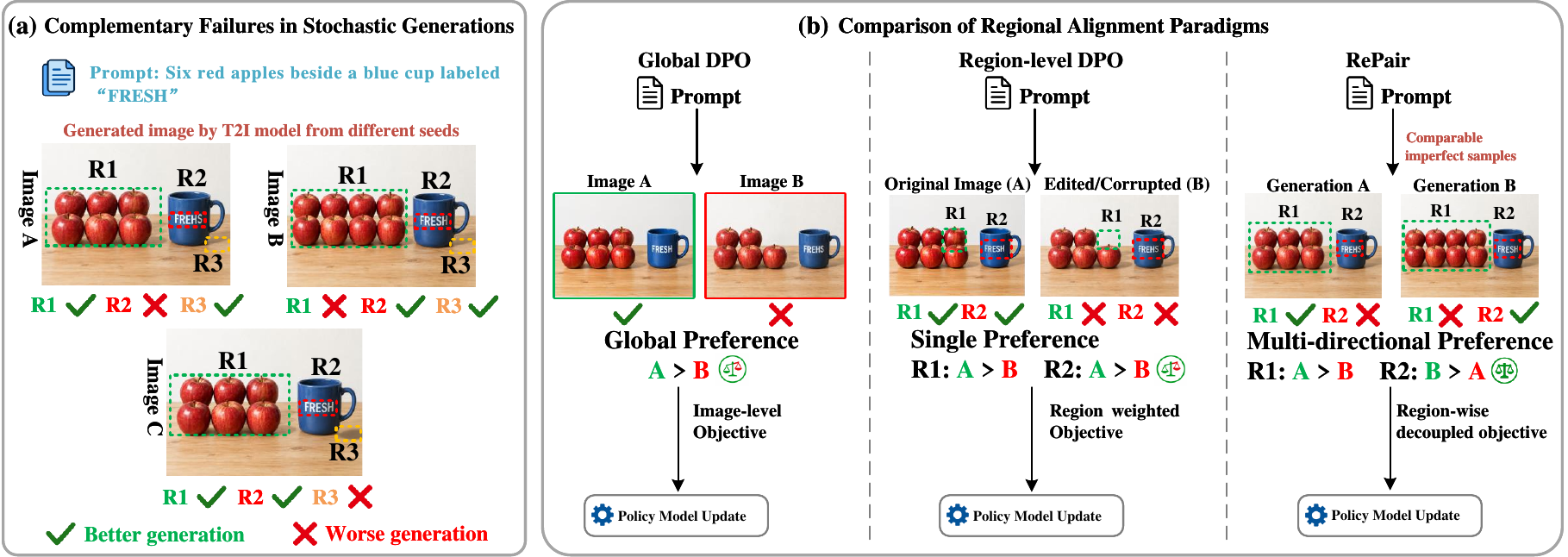}
    \vspace{-5mm}
    \caption{\textbf{Multi-directional regional preferences from stochastic generations.}
    (a) Stochastic generations naturally contain complementary local successes and failures.
    (b) Comparison between existing regional alignment paradigms and RePair, which preserves multiple regional preference directions within a single image pair.}
    \label{fig:dif}
    \vspace{-3mm}
\end{figure*}
\section{Introduction}
\label{sec:intro}
Modern text-to-image (T2I) models~\cite{qwenimage, flux2, omnigen2,zimage} exhibit remarkable generative capabilities, yet frequently struggle with localized requirements within complex compositional prompts. 
To bridge this gap, feedback-driven post-training~\cite{imagereward,richhf,draft} has emerged as an indispensable paradigm. 
However, conventional alignment approaches~\cite{diffusiondpo,Flow-GRPO} rely on monolithic feedback, evaluating an entire image with a single global reward. 
This implicitly assumes that generation artifacts are evenly distributed, directly contradicting the reality that modern T2I failures are highly localized, often manifesting as specific attribute mismatches or missing objects confined to isolated regions.

Most existing post-training methods rely on image-level supervision, assigning a single preference label to an image pair or a global reward to an entire image~\cite{diffusiondpo,Flow-GRPO}.
An excellently rendered region within an otherwise flawed generation is inadvertently penalized, while a defective region in a successful generation is mistakenly encouraged. 
Framing this within the context of preference optimization, we formalize this structural limitation as the \emph{unidirectional preference constraint}, the flawed assumption that a single preference label applies uniformly across all local regions. 
Recent region-aware preference methods~\cite{bidpo,localdpo} partially relax this assumption by introducing spatially localized supervision, but they still inherit this constraint by sharing one identical preference label per image pair. 
By forcing a uniform optimization polarity, this constraint artificially bottlenecks the learning signal and completely fails to capture the stochastic reality where local successes and failures frequently coexist within the same generation pair.

To break free from this structural constraint, we explore the intrinsic stochasticity of T2I models as a scalable, natural source of supervision. 
Because different samples generated from the same prompt realize semantic requirements with varying degrees of fidelity, natural cross-generation variance already contains rich semantic-spatial contrasts, as illustrated in Fig.~\ref{fig:dif}~(a).
A region that fails in one sample may be rendered perfectly in another, and vice versa. 
Guided by this perspective, we formalize this naturally occurring, mixed signal as \emph{multi-directional regional preferences}  (Fig.~\ref{fig:dif}~(b)).
In this paradigm, a single pair of stochastic generations can simultaneously provide multiple valid local comparisons that favor different images, effectively liberating preference learning from the unidirectional assumption.
The primary challenge in mining these natural signals lies in the \emph{local attribution problem}: independent samples often differ drastically in overall layout, making it highly unreliable to isolate local rendering variations from irrelevant global composition changes. 

\vspace{-1mm}
To address this challenge, we introduce \modelname, a novel framework that first generates \emph{comparable imperfections} via correlated sampling. 
This creates controlled variations where semantic structures remain aligned while local generation quality naturally varies.
Our pipeline subsequently grounds candidate failures, aligns semantically corresponding regions across generations, and filters out ambiguous pairs. 
Ultimately, this verification process extracts multiple verified regional preferences from the same imperfect pair, successfully capturing these multi-directional signals without forcing them to align with a single image.
Instead of aggregating these localized signals into a single pairwise preference, our framework optimizes each regional relation independently using a signed, regional objective. 
This crucial design preserves these multi-directional local comparisons within the same image pair, preventing distinct regional signals from canceling each other out.
Extensive evaluations on both JSON-conditioned and natural-language-conditioned image generators demonstrate that \modelname can effectively exploit this automatically mined supervision, achieving consistent improvements on compositional benchmarks using only 5K preference pairs.

Our contributions are summarized as:
\noindent(1) We identify the \emph{unidirectional preference constraint} as a bottleneck of prior preference learning for text-to-image generation, and formalize \emph{multi-directional regional preferences} to capture the coexisting local successes and failures within a single generation pair.
\noindent(2) We introduce \modelname, a fully automated framework that mines verified regional preferences from the intrinsic stochasticity of text-to-image generation.
\noindent(3) We propose a signed, region-normalized objective that optimizes each regional relation independently, avoiding the gradient cancellation of image-level aggregation.
\noindent(4) Extensive experiments on Ideogram~4 and FLUX.2 show that \modelname, trained on only 5K automatically mined pairs, achieves consistent gains across compositional benchmarks.

\section{Related Work}
\label{sec:related}

\subsection{Post-Training for Text-to-Image Generation}

Inspired by the success of reinforcement learning from human feedback in language models~\cite{christiano2017deep,instructgpt,dpo}, post-training has been widely adopted for text-to-image generation.
Existing approaches learn reward models from human or model-generated preferences and optimize generative models through reward backpropagation or reinforcement learning~\cite{pickapic,hpsv2,imagereward,richhf,alignprop,draft,ddpo}.
Recent studies further introduce semantic decomposition and spatially grounded feedback for more targeted compositional alignment~\cite{visionreward,rubricrl,tifa,vqascore,focusnfix,imagedoctor,spatialflowgrpo,boxflowgrpo}.
Another line directly optimizes models from preference supervision and improves preference construction, data selection, and optimization objectives~\cite{diffusiondpo,d3po,itercomp,gpo,inversiondpo,focusdiff,ospo,dfusion,diffusionsdpo}.

\subsection{Region-Level Preference Learning}

Recent studies introduce localized structures into preference optimization.
Existing approaches construct regional preference supervision through controlled editing, corruption, fusion, or object-centric perturbation~\cite{bidpo,localdpo,dfusion,ospo}, while others define preference units over predefined semantic, glyph-level, or temporal structures~\cite{iapo,glyphprinter,densedpo}.
Beyond preference construction, prior work has also improved preference reliability through inversion-based alignment, group-wise selection, and stabilized preference objectives~\cite{inversiondpo,gpo,diffusionsdpo}.
Unlike these approaches, which construct localized contrasts or define their correspondence structures before optimization, \modelname discovers semantic-spatial preference relations directly from naturally occurring variations among imperfect stochastic generations.
By leveraging these intrinsic differences, \modelname extracts multiple valid regional comparisons from the same generation pair without requiring manually designed perturbations or predefined local correspondences.

\section{\modelname: Regional Preference Learning from Paired Imperfect Generations}
\label{sec:method}
This section presents the \textbf{\modelname} method. 
We begin by reviewing the global preference formulation (Sec.~\ref{sec:preliminaries}).
We then detail the two stages of our approach: (1) discovering hidden regional preference from paired imperfect generations (Sec.~\ref{sec:preference_discovery}), and (2) optimizing these decomposed relations without enforcing a global winner (Sec.~\ref{sec:regional_optimization}).

\subsection{Preliminaries: Preference Optimization in Flow Models}
\label{sec:preliminaries}
Modern text-to-image architectures~\cite{labs2025flux1kontextflowmatching, qwenimage} widely adopt rectified flow~\cite{rectifiedflow,flowmatching}, which transports noise $z_0\sim\mathcal{N}(0,I)$ to data $x$ via the trajectory $z_t=(1-t)z_0+t x$.
The model learns a velocity field $v_\theta$ to match the target velocity $(x-z_0)$. 
For brevity, we denote the squared velocity matching error for a sample $x$ conditioned on prompt $c$ as 
\begin{equation}
    e_\theta(x, c, t, z_0) = \|v_\theta(z_t, t, c) - (x - z_0)\|_2^2.
\end{equation}
Originally introduced for diffusion models~\cite{diffusiondpo}, direct preference optimization~\cite{dpo} (DPO) is naturally extended to rectified flow models to align them using pairwise preference data $x_w \succ x_l$.
The implicit relative penalty for a sample $x$ is defined as the difference in matching errors between the policy $v_\theta$ and a reference model $v_{\mathrm{ref}}$:
\begin{equation}
    s(x, c, t, \theta) = e_\theta(x, c, t, z_0) - e_{\mathrm{ref}}(x, c, t, z_0).
\end{equation}
The policy is then optimized to reduce the matching error of the preferred sample relative to the dispreferred one:
\begin{equation}
\resizebox{0.90\columnwidth}{!}{$\displaystyle
\mathcal{L}_{\mathrm{Flow-DPO}} =
-\mathbb{E}_{t,z_0}
\left[\log\sigma\left(
-\beta\left(s(x_w,c,t,\theta)-s(x_l,c,t,\theta)\right)
\right)\right].
$}
\end{equation}

This standard formulation assumes a single, global preference relation $x_w \succ x_l$.
In contrast, \modelname replaces this monolithic assumption by considering a pair of imperfect stochastic generations $(I_A, I_B)$, decomposing their supervision into a set of localized relations $\mathcal{P}(I_A, I_B) = \{(R_k, y_k)\}_{k=1}^{K}$.
Here, $R_k$ denotes a grounded region and $y_k \in \{+1, -1\}$ indicates its preference direction.

\subsection{Discovering Hidden Regional Preferences in Imperfect Generations.}
\label{sec:preference_discovery}
\begin{figure*}[!t]
    \centering    \includegraphics[width=\textwidth]{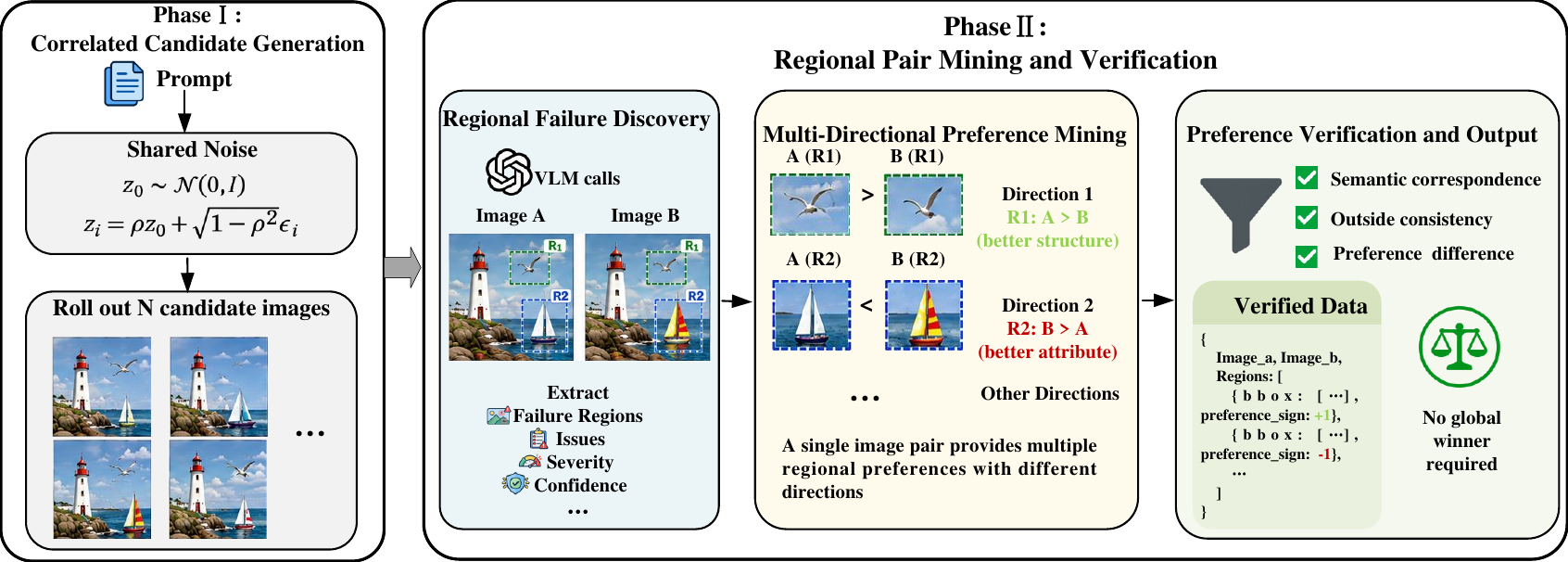}
    \caption{\textbf{\modelname Data pipeline.} We generate locally alignable candidate images via correlated generation, and leverage VLMs to mine and verify multi-directional regional preferences.}
    \label{fig:data}
    \vspace{-3mm}
\end{figure*}
As illustrated in Fig.~\ref{fig:data}, our data construction consists of two stages: we first generate a pool of structurally comparable yet locally diverse imperfect samples, and then mine verified regional preferences from their cross-generation differences.
The resulting data directly capture which generation better realizes each semantic requirement, without requiring a synthetically corrected counterpart.

\begin{algorithm}[htbp]
\caption{Independent Candidate Generation versus Correlated Candidate Generation.}
\label{alg:correlated_generation}
\begin{minipage}[t]{0.47\textwidth}
\textbf{(a) Independent Candidate Generation}
\vspace{0.25em}
\begin{algorithmic}[1]
\Require Generator $\mathcal{G}$, condition $c$, pool size $M$
\State Initialize candidate pool $\mathcal{C}\leftarrow\varnothing$
\For{$i=1,\ldots,M$}
    \State Sample $\xi_i\sim\mathcal{N}(0,\mathbf{I})$
    \State $I_i\leftarrow\mathcal{G}(c;\xi_i)$
    \State $\mathcal{C}\leftarrow\mathcal{C}\cup\{I_i\}$
\EndFor
\State \Return $\mathcal{C}$
\end{algorithmic}
\end{minipage}
\hfill
\vspace{0.5em}
\begin{minipage}[t]{0.49\textwidth}
\textbf{(b) Correlated Candidate Generation}
\vspace{0.25em}
\begin{algorithmic}[1]
\Require Generator $\mathcal{G}$, condition $c$, pool size $M$, coefficient $\rho$
\State Initialize candidate pool $\mathcal{C}\leftarrow\varnothing$
\State Sample shared noise $\xi_0\sim\mathcal{N}(0,\mathbf{I})$
\For{$i=1,\ldots,M$}
    \State Sample residual $\eta_i\sim\mathcal{N}(0,\mathbf{I})$
    \State $\xi_i\leftarrow\rho\xi_0+\sqrt{1-\rho^2}\eta_i$
    \State $I_i\leftarrow\mathcal{G}(c;\xi_i)$
    \State $\mathcal{C}\leftarrow\mathcal{C}\cup\{I_i\}$
\EndFor
\State \Return $\mathcal{C}$
\end{algorithmic}
\end{minipage}
\end{algorithm}

\paragraph{Correlated Candidate Generation}
\label{correlated_generation}
The challenge in discovering preferences from stochastic generations is the local attribution problem.
Independent sampling drastically alters global layout, entangling semantic correctness with irrelevant structural variations and rendering regional attribution unreliable. 
To restrict this global variance, we introduce \emph{Correlated Candidate Generation} (Algorithm~\ref{alg:correlated_generation} b).
Rather than using independent noise, each candidate $\xi_i$ blends a shared base Gaussian $\xi_0$ with an independent residual $\eta_i$, governed by a correlation coefficient $\rho$. 
This aligns the global layout while preserving natural local diversity, yielding \emph{comparable imperfections} where local successes and failures can be precisely isolated and contrasted.

\begin{figure*}[!t]
    \centering
    \includegraphics[width=\textwidth]{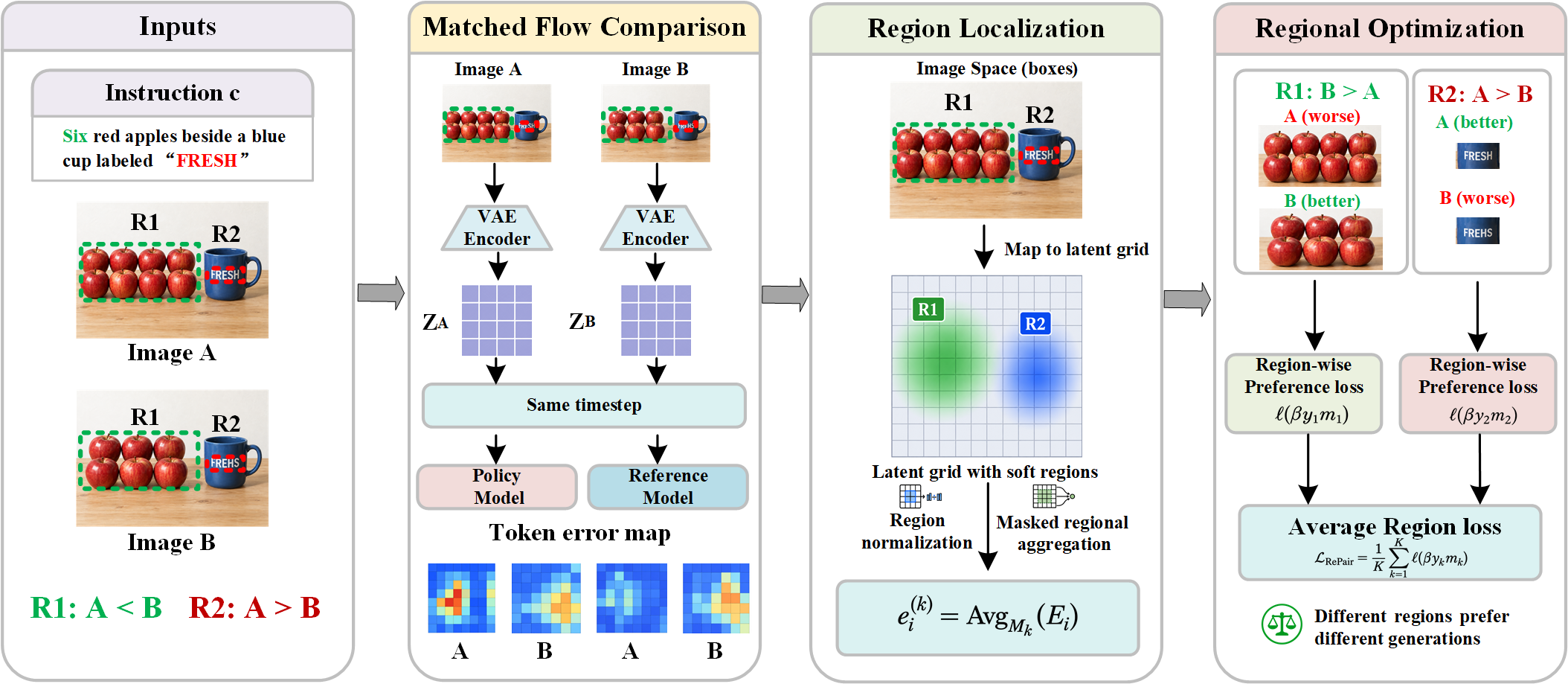}
    \vspace{-3mm}
    \caption{\textbf{Overview of \modelname optimization method.} Token-level error maps are extracted, spatially localized to specific regions, and normalized. Each regional relation is then optimized independently to preserve multi-directional preferences.}
    \label{fig:overview}
\end{figure*}
\paragraph{Regional Preference Mining and Verification.}
\label{regional_mining}
Throughout the entire process, we use GPT-5.6 Sol~\cite{gpt56sol} as the visual annotator.
Given the candidate pool $\mathcal{C}=\{I_i\}_{i=1}^{M}$, extracting multi-directional preferences proceeds through localization, attribution, and verification.
\textbf{Localization} grounds semantic failures to specific regions, extracting a corresponding spatial mask $R_k$.
\textbf{Attribution} evaluates candidate pairs $(I_A, I_B)$ across matched regions, assigning a preference direction $y_k \in \{+1, -1\}$ to the generation with superior local realization.
\textbf{Verification} then ensures the overall reliability of the extracted relations. 
To prevent the comparative signal from being corrupted by unintended changes outside the selected regions, we enforce an \emph{outside-consistency} constraint based on spatially corresponding visual features:
\begin{equation}
\resizebox{0.88\columnwidth}{!}{$\displaystyle
S_{\mathrm{out}}(I_A,I_B)
=
\frac{1}{|\Omega_{\mathrm{out}}|}
\sum_{p\in\Omega_{\mathrm{out}}}
\cos\!\left(\Phi_p(I_A),\Phi_p(I_B)\right)
\ge \tau
$}
\end{equation}
where $\Phi_p(\cdot)$ denotes the DINOv2-Base~\cite{oquab2023dinov2} feature at patch $p$, $\Omega_{\mathrm{out}}$ denotes the set of corresponding patches outside all selected preference regions, and $\tau$ is the consistency threshold.
Beyond this constraint, candidates undergo a coarse-to-fine filtering pipeline to eliminate ambiguous semantic comparisons.
The completely verified output yields the decomposed set of regional relations defined in Sec.~\ref{sec:preliminaries}:
\begin{equation}
\resizebox{0.85\columnwidth}{!}{$\displaystyle
\mathcal{P}(I_A,I_B)
=
\{(R_k,y_k)\}_{k=1}^{K},
\quad
y_k=
\begin{cases}
+1, & I_A\succ_{R_k}I_B,\\
-1, & I_B\succ_{R_k}I_A.
\end{cases}
$}
\label{eq:regional_preference_set}
\end{equation}
This representation preserves reliable local comparisons and supports diverse directional preferences in one pair.

\subsection{Learning from Multi-Directional Regional Preferences}
\label{sec:regional_optimization}
The image-level formulation in Sec.~\ref{sec:preliminaries} assigns a single, global preference relation to each image pair. Our mined supervision is intrinsically decomposed: a single pair provides a set of valid relations, potentially with complementary preference directions. As illustrated in Fig.~\ref{fig:overview}, we localize the underlying flow-matching signal to each verified region and optimize these relations independently.

\paragraph{Preference Scoring over Semantic Regions.}
\label{regional_score}
Let $e_{\theta}(p;I_i,c,t,z_0)$ denote the flow-matching error at spatial token $p$ for image $I_i$, where $i\in\{A,B\}$. 
Rather than reducing this error over the entire latent representation, we aggregate it within the support of regional relation $k$. 
Given a soft region mask $M_i^{(k)}$, the region-normalized preference score is as follows:
\begin{equation}
\resizebox{0.88\columnwidth}{!}{$\displaystyle
s_{\theta,i}^{(k)}
=
-\frac{
\sum_p M_i^{(k)}(p)\,e_\theta(p;I_i,c,t,z_0)
}{
\sum_p M_i^{(k)}(p)+\varepsilon
},
\quad i\in\{A,B\}
$}
\label{eq:regional_flow_score}
\end{equation}
The reference score $s_{\mathrm{ref},i}^{(k)}$ is computed analogously. 
This spatial normalization ensures the preference signal is invariant to region size, preventing larger objects from dominating the optimization. 
Both images are evaluated under identical timesteps and noise realizations to eliminate confounding stochasticity. 
We define the reference-corrected regional score as $a_i^{(k)}=s_{\theta,i}^{(k)}-s_{\mathrm{ref},i}^{(k)}$, and the regional preference margin as $m_k=a_A^{(k)}-a_B^{(k)}$. 
Since larger regional scores correspond to lower flow-matching errors, $m_k>0$ favors $I_A$ and $m_k<0$ favors $I_B$. 
Thus, the underlying flow-matching comparison is preserved, while its unit of supervision is refined from the whole generation to an individual semantic-spatial region.

\vspace{-10mm}
\paragraph{Region-wise Preference Optimization}
\label{regional_objective}
For relation $k$, we encode its preference direction by $y_k\in\{-1,+1\}$, where $y_k=+1$ denotes $I_A\succ_{R_k}I_B$ and $y_k=-1$ denotes $I_B\succ_{R_k}I_A$. 
The signed margin $y_km_k$ therefore provides a unified orientation even when different regions of the same pair favor different generations.
Rather than aggregating regional margins into a single image-level comparison, \modelname applies the preference objective to each relation:
\begin{equation}
    \mathcal{L}_{\mathrm{RePair}}
    =
    \mathbb{E}_{\mathcal{P},t,z_0}
    \left[
        \frac{w(t)}{K}
        \sum_{k=1}^{K}
        -\log\sigma\!\left(
            \beta y_km_k
        \right)
    \right]
\label{eq:repair_objective}
\end{equation}
\begin{table*}[!htbp]
\centering
\caption{
\textbf{Main results on FLUX.2-klein-base-9B.}
\modelname consistently improves compositional text-to-image generation across three standard benchmarks.
}
\label{tab:main_results}

\small


\setlength{\tabcolsep}{4pt}

\begin{tabular}{lccccccc}
\toprule
\multicolumn{8}{c}{\textbf{GenEval}}\\
\midrule
Method
& Single Obj.
& Two Obj.
& Counting
& Colors
& Position
& Color Attr.
& Overall\\
\midrule
Base
&0.99&0.92&0.82&0.90&0.65&0.67&0.83\\

SFT
&0.99&0.93&0.83&0.89&0.63&0.68&0.83\\

Vanilla DPO~\cite{diffusiondpo}
&0.99&0.94&0.84&0.92&0.66&0.67&0.84\\

BiDPO~\cite{bidpo}
&1.00 & 0.94 & 0.83 & 0.92 & 0.66 & 0.68 & 0.84\\

\textbf{RePair}
&\textbf{1.00}
&\textbf{0.96}
&\textbf{0.85}
&\textbf{0.93}
&\textbf{0.78}
&\textbf{0.72}
&\textbf{0.87}\\
\bottomrule
\end{tabular}

\vspace{2mm}


\setlength{\tabcolsep}{5pt}

\begin{tabular}{lcccccc}
\toprule
\multicolumn{7}{c}{\textbf{DPG-Bench}}\\
\midrule
Method
& Global
& Entity
& Attribute
& Relation
& Other
& Overall\\
\midrule

Base
&83.51&91.49&89.67&94.33&85.30&85.41\\

SFT
&84.19&91.46&89.58&94.32&86.20&85.47\\

Vanilla DPO~\cite{diffusiondpo}
&83.74&91.50&89.65&94.33&86.50&85.55\\

BiDPO~\cite{bidpo}
&84.73 & 91.58 & 89.74 & 94.30 & 86.20 & 85.72\\

\textbf{RePair}
&83.53
&\textbf{91.90}
&\textbf{89.97}
&\textbf{94.38}
&\textbf{88.60}
&\textbf{86.29}\\

\bottomrule
\end{tabular}

\vspace{2mm}


\setlength{\tabcolsep}{5pt}

\begin{tabular}{lcccccc}
\toprule
\multicolumn{7}{c}{\textbf{OneIG-Bench EN}}\\
\midrule
Method
& Alignment
& Text
& Reasoning
& Style
& Diversity
& Overall\\
\midrule

Base
&0.867&0.909&0.302&0.445&0.212&0.547\\

SFT
&0.871&0.921&0.311&0.439&0.181&0.544\\

Vanilla DPO~\cite{diffusiondpo}
&0.868&0.921&0.305&0.444&0.210&0.549\\

BiDPO~\cite{bidpo}
&0.870 & 0.916 & 0.305 & 0.436 & 0.200 & 0.545\\
\textbf{\modelname}
& \textbf{0.917}
& \textbf{0.983}
& \textbf{0.312}
& \textbf{0.453}
& \textbf{0.216}
& \textbf{0.576}\\

\bottomrule
\end{tabular}
\vspace{-3mm}
\end{table*}
where $\mathcal{P}$ denotes the regional preference set, $K$ is the number of verified relations, $\beta$ controls the preference strength, and $w(t)$ denotes the timestep weighting.
Summing the regional margins before the loss computation would lead to gradient cancellation, where local successes and failures within the same image pair neutralize each other.
By computing the objective for each relation independently, \modelname explicitly preserves the exact optimization direction for every semantic requirement.
A formal analysis of regional preference decomposition is provided in Appendix~B.

\section{Experiments}
\subsection{Experimental Setup}
\label{sec:exp_setup}
\paragraph{Implementation Details.}
Following Sec.~\ref{sec:preference_discovery}, we construct the preference dataset by mining regional relations from imperfect stochastic generations.
Detailed statistics of the mined preference structures are provided in Appendix~D.
For the two evaluated text-to-image models, the datasets contain approximately 5K image pairs with verified regional preference relations.
Detailed descriptions of the training data and configurations for both \modelname and the comparison baselines are provided in Appendix~C.1.

\paragraph{Evaluation Protocol.}
We evaluate \modelname on two representative text-to-image models with different conditioning interfaces, including Ideogram~4~\cite{ideogram4} with structured JSON prompts and FLUX.2-klein-base-9B~\cite{flux2} with natural-language prompts.
For Ideogram~4, we follow its official structured-generation evaluation protocol. Specifically, we use 7Bench~\cite{sevenbench} mIoU for layout control, SpatialGenEval~\cite{spatialgeneval} spatial accuracy for spatial reasoning, PRISM-Bench~\cite{prismbench} for prompt alignment, and X-Omni OCR~\cite{xomni} for text rendering.
For FLUX.2-klein-base-9B, we use standard natural-language T2I benchmarks, including GenEval~\cite{geneval}, DPG-Bench~\cite{dpgbench}, and OneIG-Bench EN~\cite{oneigbench}.
Ideogram~4 strictly requires structured JSON inputs. We exclude it from standard benchmarks because translating natural language prompts would require an external LLM, confounding the evaluation with external reasoning capabilities and compromising fair comparisons.







\begin{table}[t]
\centering
\caption{\textbf{Main results on Ideogram 4.}
We evaluate four capabilities following the official evaluation
protocol. Layout control with 7Bench~\cite{sevenbench} mIoU,
spatial reasoning with Spatial-GenEval~\cite{spatialgeneval}
spatial accuracy, prompt alignment with PRISM~\cite{prismbench},
and text rendering with X-Omni~\cite{xomni} OCR.}
\label{tab:ideogram_main}

\begingroup
\scriptsize
\setlength{\tabcolsep}{2pt}

\resizebox{0.98\columnwidth}{!}{%
\begin{tabular}{@{}lcccc@{}}
\toprule
Method
& Layout Control
& Spatial Reasoning
& Prompt Alignment
& Text Rendering \\
\midrule
Base
& 0.69 & 0.84 & 0.92 & 0.97 \\

SFT
& 0.68 & 0.81 & 0.90 & 0.95 \\

Vanilla DPO~\cite{diffusiondpo}
& 0.70 & 0.83 & 0.89 & 0.96 \\

BiDPO~\cite{bidpo}
& 0.70 & 0.83 & 0.91 & 0.97 \\

\textbf{RePair}
& \textbf{0.72}
& \textbf{0.85}
& \textbf{0.93}
& \textbf{0.98} \\
\bottomrule
\end{tabular}%
}
\endgroup

\vspace{-3mm}
\end{table}

\begin{figure*}[!t]
    \centering
    \includegraphics[width=\textwidth]
    {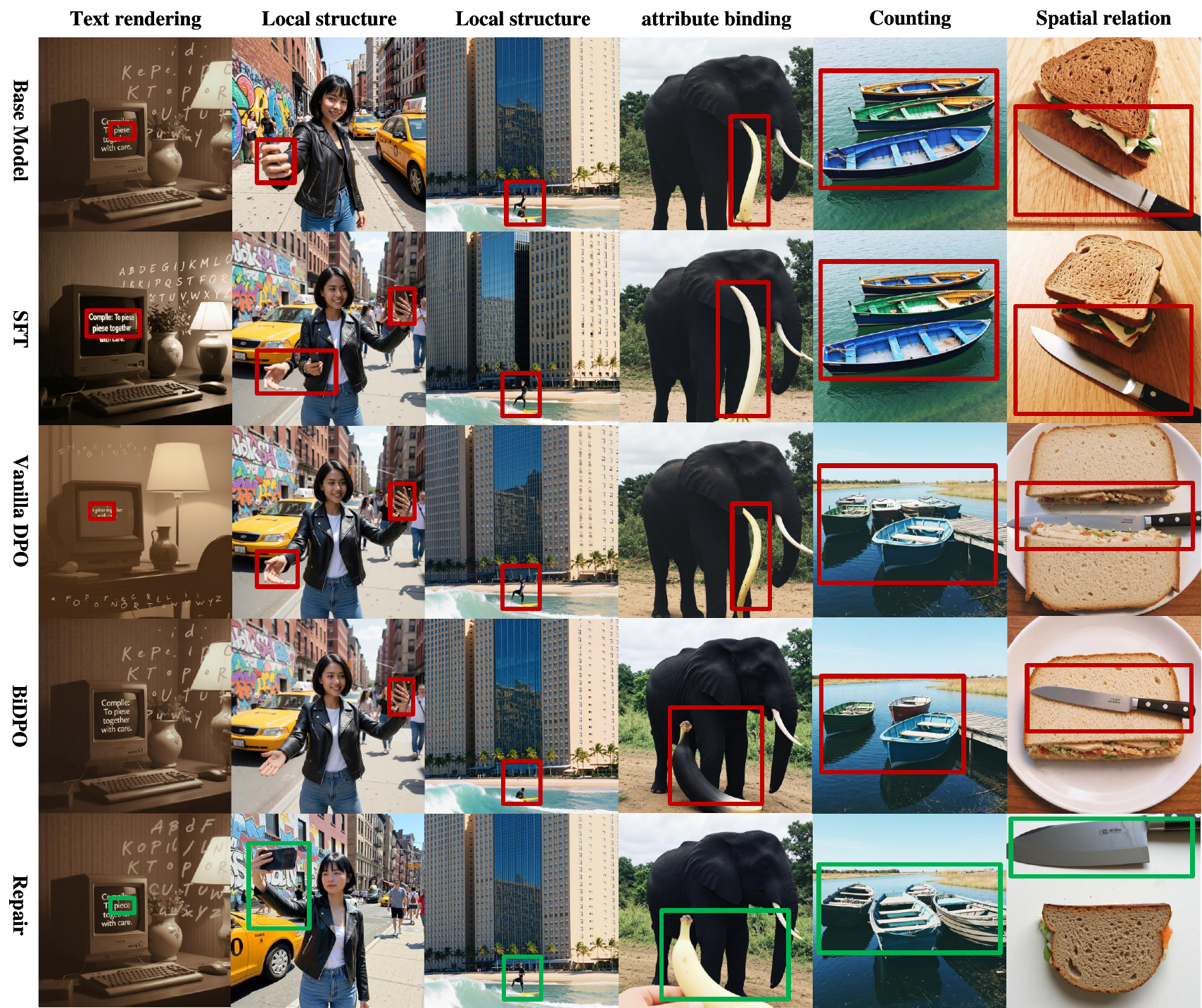}
    \vspace{-5mm}
    \caption{\textbf{Qualitative comparison of different methods.}
    \modelname better resolves diverse localized errors, including text rendering, local structure, attribute binding, counting, and spatial relations.}
    \label{fig:qualitative}
    \vspace{-3mm}
\end{figure*}
\subsection{Main Results}
\label{sec:main_results}
We evaluate the effectiveness of \modelname on two distinct architectures, comparing it against the Base, SFT, Vanilla DPO, and region-aware BiDPO~\cite{bidpo} baselines.
As shown in Table~\ref{tab:main_results}, \modelname consistently improves FLUX.2-klein-base-9B across three standard text-to-image benchmarks.
Specifically, it increases the overall scores on GenEval from $0.83$ to $0.87$, on DPG-Bench from $85.41$ to $86.29$, and on OneIG-Bench EN from $0.547$ to $0.576$.
Notably, \modelname also surpasses BiDPO across all three benchmarks, demonstrating the advantage of multi-directional regional preferences over conventional region-aware supervision.
Similarly, on Ideogram~4 with structured JSON conditioning (Table~\ref{tab:ideogram_main}), \modelname achieves the best results across all four evaluated capabilities, outperforming BiDPO in layout control, spatial reasoning, prompt alignment, and text rendering.
Overall, these consistent improvements across both architectures demonstrate that \textbf{multi-directional regional supervision provides more effective optimization signals for enforcing localized semantic constraints and resolving complex object relationships.}

To further assess the robustness of our results, we report multi-seed evaluations in Appendix~A.4, examining the consistency of performance improvements across different random seeds.
Moreover, since our primary experiments are conducted on relatively strong base models with limited room for improvement, we provide additional results on a weaker backbone in Appendix~A.5 to further evaluate the effectiveness of \modelname under lower baseline performance.
Finally, Appendix~A.6 presents additional comparisons with representative region-aware reward-based RL post-training and training-free inference-time steering methods on FLUX.2-klein-base-9B.

As shown in Table~\ref{tab:sota}, we compare FLUX.2-klein-base-9B aligned via \modelname against representative T2I models, including OmniGen2~\cite{omnigen2}, Qwen-Image~\cite{qwenimage}, FLUX.1-dev~\cite{flux}, and Z-Image~\cite{zimage}. 
Beyond consistently outperforming its base model across three benchmarks, \modelname achieves the highest score on OneIG-Bench EN among all evaluated models. 
Furthermore, it remains highly competitive with stronger systems such as Qwen-Image and OmniGen2, underscoring the efficiency of our regional preference optimization.
\begin{table}[t]
\centering

\caption{
\textbf{Comparison with representative text-to-image models.}
All results are evaluated under their corresponding official benchmark protocols.
}
\label{tab:sota}

\resizebox{\linewidth}{!}{
\begin{tabular}{lccc}
\toprule
Model
& GenEval $\uparrow$
& DPG-Bench $\uparrow$
& OneIG-Bench EN $\uparrow$ \\
\midrule

OmniGen2~\cite{omnigen2}
& \textbf{0.95}
& 83.57
& 0.475 \\

Qwen-Image~\cite{qwenimage}
& 0.87
& \textbf{88.32}
& 0.539 \\

FLUX.1-dev~\cite{flux}
& 0.66
& 83.84
& 0.434 \\

Z-Image~\cite{zimage}
& 0.84
& 88.14
& 0.546 \\

\midrule

FLUX.2-klein-base-9B (baseline)~\cite{flux2}
& 0.83
& 85.41
& 0.547 \\

\textbf{+ \modelname}
& 0.87
& 86.29
& \textbf{0.576} \\

\bottomrule
\end{tabular}
}
\end{table}
Furthermore, we additionally evaluate \modelname on the official HPS v2.1 benchmark.
As reported in Appendix~A.3, \modelname consistently improves HPS v2.1 scores across both FLUX.2 and Ideogram 4, indicating that the proposed regional preference optimization does not compromise general visual quality.
\paragraph{Qualitative Results.}
Figure~\ref{fig:qualitative} presents qualitative comparisons among Base, SFT, Vanilla DPO, BiDPO~\cite{bidpo} and \modelname  on FLUX.2-klein-base-9B.
Compared with the baselines, \modelname consistently resolves localized generation failures while preserving the overall scene.
\textbf{The improvements span a range of compositional requirements, including text rendering, structural consistency, attribute binding, counting, and spatial relations.}
These observations are consistent with our quantitative results, showing that multi-directional regional supervision provides precise optimization signals for satisfying complex constraints.

\subsection{Ablation Studies}
\label{sec:ablation}

We conduct ablation studies on FLUX.2-klein-base-9B~\cite{flux2} using a stratified subset of OneIG-Bench EN~\cite{oneigbench}.
Specifically, we sample 20 prompts from each of its five subsets, corresponding to Alignment, Text, Reasoning, Style, and Diversity, resulting in 100 prompts in total.
All variants isolate the studied factor while keeping the setup fixed.

\begin{table}[t]
\centering
\caption{\textbf{Ablation of core design components of \modelname.}
All variants use matched numbers of regional preference relations for downstream training.}
\label{tab:ablation_core}
\resizebox{\linewidth}{!}{
\begin{tabular}{lcccccc}
\toprule
Variant
& Alignment
& Text
& Reasoning
& Style
& Diversity
& Overall \\
\midrule

w/o Correlated Generation
& 0.855
& 0.805
& 0.294
& 0.425
& \textbf{0.208}
& 0.517 \\

w/o Consistency Verification
& 0.879
& 0.862
& 0.304
& 0.429
& 0.199
& 0.535 \\

Uni-directional Only
& 0.878
& 0.840
& 0.301
& 0.424
& 0.199
& 0.528 \\

\textbf{Full \modelname}
& \textbf{0.880}
& \textbf{0.879}
& \textbf{0.311}
& \textbf{0.438}
& 0.200
& \textbf{0.542} \\

\bottomrule
\end{tabular}}
\vspace{-5mm}
\end{table}
\paragraph{Regional Preference Construction.}
As shown in Table~\ref{tab:ablation_core}, we examine the contributions of key components in our regional preference learning pipeline.
Removing correlated generation causes the largest performance drop, as independent sampling introduces structural variations that make regional comparisons unreliable.
Omitting consistency verification also reduces the overall score to $0.535$ by introducing noisy regional preferences.
Importantly, restricting each image pair to a single preference direction, without changing the underlying image pairs, decreases the score from $0.542$ to $0.528$.
These results show that correlated generation is essential for obtaining reliable regional preferences, but reliable preferences alone are insufficient.
\textbf{Multi-directional optimization further improves performance by exploiting complementary regional comparisons that would otherwise be discarded.}

\begin{table}[htbp]
\centering
\caption{\textbf{Analysis of regional supervision design choices.}
We study the effect of the number of regional preferences per pair and regional loss weighting.}
\label{tab:ablation_supervision}

\begingroup
\footnotesize
\setlength{\tabcolsep}{2pt}
\renewcommand{\arraystretch}{1.1}

\resizebox{\columnwidth}{!}{%
\begin{tabular}{@{}c|cccccc@{}}
\toprule
\multicolumn{7}{c}{\textbf{Number of Regional Preferences}} \\
\midrule
Regions ($1\sim K$)
& Alignment & Text & Reasoning & Style & Diversity & Overall \\
\midrule

1 & \textbf{0.886} & 0.843 & 0.302 & 0.418 & 0.199 & 0.530 \\
2 & 0.880 & 0.845 & 0.304 & 0.423 & 0.198 & 0.530 \\
3 & 0.880 & 0.848 & 0.305 & 0.430 & 0.200 & 0.533 \\
4 & 0.882 & 0.852 & 0.304 & 0.428 & \textbf{0.201} & 0.534 \\
5 & 0.882 & \textbf{0.879} & \textbf{0.311} & \textbf{0.438} & 0.200 & \textbf{0.542} \\

\midrule
\multicolumn{7}{c}{\textbf{Region Weighting}} \\
\midrule
Weighting
& Alignment & Text & Reasoning & Style & Diversity & Overall \\
\midrule

Preference-Strength
& \textbf{0.881} & 0.856 & 0.305 & 0.418 & \textbf{0.201} & 0.536 \\

Uniform
& 0.880 & \textbf{0.879} & \textbf{0.311} & \textbf{0.438} & 0.200 & \textbf{0.542} \\

\bottomrule
\end{tabular}%
}

\endgroup
\vspace{-8mm}
\end{table}

\paragraph{Regional Supervision Configuration.}
Table~\ref{tab:ablation_supervision} analyzes the use of regional supervision during training.
Using more verified regional relations improves the overall score from $0.530$ to $0.542$, while uniform weighting outperforms preference-strength weighting ($0.542$ vs.~$0.536$).
These results indicate that \textbf{effective regional supervision benefits from retaining multiple complementary relations and optimizing them with uniform weighting.}

%
\section{Conclusion}
In this work, we introduced \modelname, a framework that transforms the stochastic diversity of text-to-image generation into fine-grained preference supervision. 
Unlike existing approaches that rely on manually constructed contrasts with unidirectional preference signals, \modelname discovers naturally occurring semantic-spatial relations from imperfect generations.
By combining correlated candidate generation, visual grounding, and a region-wise preference objective, \modelname enables a single image pair to provide multiple regional preferences with different directions.
Extensive experiments on FLUX.2 and Ideogram~4 demonstrate that \modelname achieves consistent improvements in compositional alignment using only 5K automatically mined preference pairs.
Appendix~F discusses limitations and future work.

\section*{LLM Usage Statement}

We used OpenAI's ChatGPT to assist with manuscript writing,
including language polishing, grammar correction, clarity
improvement, and LaTeX formatting.
We also used GPT-5.6 Sol, Claude Sonnet 5, and Qwen3.8-27B
for visual annotation and evaluation during data construction
and robustness experiments, primarily to identify localized
generation failures and extract regional preference relations.
GPT-Image2 was used for correcting generated images in SFT
data construction.

All AI-assisted outputs were reviewed and verified by the
authors before use. Generative AI tools were not used to
originate research ideas, design the core methodology, or
derive theoretical results.The authors take full responsibility for the methodology, experimental results, scientific claims, and final manuscript.
\bibliographystyle{utils/ieeenat_fullname}
\bibliography{main}



\clearpage

\appendix
\raggedbottom
\renewcommand{\theHsection}{appendix.\Alph{section}}
\renewcommand{\theHsubsection}{appendix.\Alph{section}.\arabic{subsection}}


\section*{Appendix Contents}
\label{Appendov}

\vspace{0.5em}

\appsecitem{AppendA}{Additional Experimental Results}

\appsubsecitem{sec:human_validation}
{Human Validation of Regional Preferences}

\appsubsecitem{sec:vlm_robustness}
{Robustness to Different VLMs}

\appsubsecitem{sec:hps_eval}
{Visual Quality Evaluation with HPS v2.1}

\appsubsecitem{sec:multi_seed}
{Multi-seed Evaluations}

\appsubsecitem{sec:sdxl_results}
{Additional Results on a Weaker Backbone}

\appsubsecitem{sec:rl_steering_comparison}
{Comparison with RL-Based and Training-Free Methods}

\appsecitem{AppendB}
{Analysis of Regional Preference Decomposition}

\appsecitem{AppendC}{Implementation Details}

\appsubsecitem{sec:training_config}
{Training Data and Configurations}

\appsubsecitem{sec:mining_details}
{Regional Preference Mining Details}

\appsubsecitem{sec:ablation_details}
{Ablation Details}

\appsecitem{AppendD}{Regional Preference Statistics}

\appsubsecitem{sec:dataset_overview}
{Dataset Overview}

\appsubsecitem{sec:preference_distribution}
{Preference Structure Distribution}

\appsecitem{AppendE}{Additional Qualitative Examples}

\appsecitem{AppendF}{Limitations and Future Work}


\section{Additional Experimental Results}
\label{AppendA}

\subsection{Human Validation of Regional Preferences}
\label{sec:human_validation}

To assess the reliability of the automatically mined regional preferences, we conduct a human evaluation on both RePair-FLUX and RePair-Ideogram. To ensure that the evaluation covers preference pairs with different numbers of regional relations, we stratify the samples according to the number of verified regions $K$. For each $K\in\{1,2,3,4,5\}$, we randomly sample 20 image pairs, resulting in 100 evaluated pairs and 300 regional relations for each model. For every regional relation, the annotator are presented with the original text prompt, the paired generations, and the corresponding regional bounding boxes, while the automatically generated failure descriptions, severity scores, and preference labels are hidden.
Each regional relation is independently evaluated by a human annotator.

We evaluate the mined supervision from two aspects. \textbf{Region Validity} measures whether the localized region corresponds to a meaningful semantic component exhibiting a generation difference relevant to the prompt, while \textbf{Preference Agreement} measures whether the automatically mined regional preference agrees with the human judgment for that region. As shown in Table~\ref{tab:human_validation}, RePair-FLUX achieves a region validity of $0.977$ and a preference agreement of $0.973$, while RePair-Ideogram achieves $0.967$ and $0.967$, respectively. The consistently high agreement across both models indicates that the proposed mining pipeline can reliably identify meaningful regional differences and assign preference relations that are well aligned with human judgments.

\begin{table}[t]
\centering
\caption{\textbf{Human validation of automatically mined regional preferences.}
We sample 20 preference pairs for each number of regional relations
$K\in\{1,2,3,4,5\}$, resulting in 100 image pairs and 300 evaluated
regional relations for each model.}
\label{tab:human_validation}

\resizebox{0.98\columnwidth}{!}{%
\begin{tabular}{lcccc}
\toprule
Dataset & \# Pairs & \# Regions & Region Validity & Preference Agreement \\
\midrule
RePair-FLUX & 100 & 300 & 0.977 & 0.973 \\
RePair-Ideogram & 100 & 300 & 0.967 & 0.967 \\
\bottomrule
\end{tabular}%
}
\end{table}

\subsection{Robustness to Different VLMs}
\label{sec:vlm_robustness}

To examine whether \modelname depends on a particular vision-language model for regional preference mining, we conduct a controlled robustness study using GPT-5.6 Sol~\cite{gpt56sol}, Claude Sonnet 5~\cite{sonnet5systemcard}, and Qwen3.8-27B~\cite{qwen38} as three different VLM annotators. 
All three VLMs operate on the same FLUX.2 candidate generations and independently perform regional failure discovery and preference verification using the same prompts, matching rules, and consistency filters. To control for differences in mining yield, we uniformly sample 1K preference pairs from the data mined by each VLM while approximately matching the distribution of the number of regional relations per pair. We then train three \modelname variants using identical model configurations, optimization settings, and training budgets, such that the mining VLM is the only factor that varies.

We first examine the reliability of the resulting regional supervision. Following the same human-validation protocol in Appendix~\ref{sec:human_validation}, we stratify the mined preference pairs according to the number of verified regional relations $K$. For each VLM and each $K\in\{1,2,3,4,5\}$, we randomly sample 20 image pairs, resulting in 100 evaluated pairs and 300 regional relations per VLM. We then manually assess Region Validity and Preference Agreement for all sampled relations. Table~\ref{tab:vlm_mining_robustness} reports the corresponding results.

\begin{table}[t]
\centering
\caption{\textbf{Reliability of regional preferences mined by different VLMs.}
For each VLM, we sample 20 preference pairs for each number of regional
relations $K\in\{1,2,3,4,5\}$, resulting in 100 image pairs and
300 evaluated regional relations.}
\label{tab:vlm_mining_robustness}

\resizebox{0.98\columnwidth}{!}{%
\begin{tabular}{lcccc}
\toprule
Mining VLM & \# Pairs & \# Regions & Region Validity & Preference Agreement \\
\midrule
GPT-5.6 Sol~\cite{gpt56sol} & 100 & 300 & 0.977 & 0.973 \\
Claude Sonnet 5~\cite{sonnet5systemcard} & 100 & 300 & 0.967 & 0.960 \\
Qwen3.8-27B~\cite{qwen38} & 100 & 300 & 0.950 & 0.950 \\
\bottomrule
\end{tabular}%
}
\end{table}

We further evaluate whether the choice of mining VLM affects downstream preference optimization. 
Following the stratified evaluation protocol used in our controlled studies, we construct a 100-prompt evaluation set from OneIG-Bench EN~\cite{oneigbench} by randomly sampling 20 prompts from each of its five evaluation subsets, corresponding to Alignment, Text, Reasoning, Style, and Diversity.
The same 100 prompts, generation settings, and evaluation protocol are used for all three variants. We report the five OneIG-Bench evaluation dimensions, including Alignment, Text, Reasoning, Style, and Diversity, together with the overall score in Table~\ref{tab:vlm_downstream_robustness}.

\begin{table}[htbp]
\centering
\caption{\textbf{Downstream robustness to different VLMs for regional preference mining.}
Each variant is trained on 1K preference pairs mined from the same candidate pool.
Evaluation uses a stratified 100-prompt subset of OneIG-Bench EN,
obtained by sampling 20 prompts from each of its five evaluation subsets.}
\label{tab:vlm_downstream_robustness}

\resizebox{0.98\columnwidth}{!}{%
\begin{tabular}{lcccccc}
\toprule
Mining VLM & Alignment & Text & Reasoning & Style & Diversity & Overall \\
\midrule
GPT-5.6 Sol~\cite{gpt56sol}
& 0.868 & 0.875 & 0.311 & 0.437 & 0.206 & \textbf{0.539} \\

Claude Sonnet 5~\cite{sonnet5systemcard}
& 0.863 & 0.879 & 0.309 & 0.440 & 0.201 & 0.538 \\

Qwen3.8-27B~\cite{qwen38}
& 0.855 & 0.863 & 0.313 & 0.439 & 0.207 & 0.535 \\
\bottomrule
\end{tabular}%
}
\end{table}

As shown in Tables~\ref{tab:vlm_mining_robustness} and~\ref{tab:vlm_downstream_robustness}, all three VLMs produce regional preferences with high human validity and preference agreement, with both metrics remaining at or above $0.950$. The corresponding \modelname variants also achieve highly comparable downstream performance, with overall OneIG-Bench scores ranging only from $0.535$ to $0.539$. These results suggest that current strong VLMs are generally capable of reliably identifying and comparing localized generation differences, making them suitable for regional preference mining in \modelname.

\subsection{Visual Quality Evaluation with HPS v2.1}
\label{sec:hps_eval}

To examine whether regional preference optimization compromises the overall visual quality of generated images, we further evaluate the models on the official HPS v2.1 benchmark~\cite{hpsv2}.
Since Ideogram~4 requires structured JSON inputs, we use an external LLM to expand each HPS prompt and convert it into the corresponding JSON format before generation.
The same converted prompts are used for both the Ideogram~4 base model and its \modelname variant, such that this evaluation serves as a controlled comparison of visual quality rather than a cross-model benchmark.
As shown in Table~\ref{tab:hpsv21}, \modelname consistently improves HPS v2.1 scores across all four evaluation categories for both FLUX.2 and Ideogram~4.
The average score increases from 28.8867 to 29.0613 on FLUX.2 and from 22.3267 to 22.6055 on Ideogram~4.
These results indicate that the compositional improvements brought by \modelname do not come at the expense of general visual quality.

\begin{table}[htbp]
\centering
\caption{\textbf{Evaluation on HPS v2.1.}
Higher scores indicate better human preference alignment.}
\label{tab:hpsv21}

\resizebox{0.98\columnwidth}{!}{%
\begin{tabular}{lccccc}
\toprule
Model & Concept-Art & Photo & Anime & Paintings & Average $\uparrow$ \\
\midrule
FLUX.2
& 29.0004 & 27.1512 & 30.2323 & 29.1630 & 28.8867 \\

FLUX.2 + \modelname
& \textbf{29.1474} & \textbf{27.3307} & \textbf{30.4336}
& \textbf{29.3334} & \textbf{29.0613} \\
\midrule
Ideogram 4
& 21.9925 & 21.8568 & 23.9854 & 21.4722 & 22.3267 \\

Ideogram 4 + \modelname
& \textbf{22.3424} & \textbf{22.0654} & \textbf{24.1804}
& \textbf{21.8337} & \textbf{22.6055} \\
\bottomrule
\end{tabular}%
}
\end{table}

\subsection{Multi-seed evaluations}
\label{sec:multi_seed}
We evaluate all methods using three random seeds (42, 123, and 2026) and report the mean and standard deviation. As shown in Table~\ref{tab:multi_seed}, \modelname consistently achieves the best performance across all three benchmarks, with relatively small standard deviations, demonstrating the robustness of its improvements across different random seeds.

\begin{table}[htbp]
\centering
\caption{\textbf{Multi-seed evaluation on FLUX.2-klein-base-9B.}
Results are reported as mean $\pm$ standard deviation over three random seeds.}
\label{tab:multi_seed}

\resizebox{0.98\columnwidth}{!}{%
\begin{tabular}{lcccc}
\toprule
Method
& Seed
& GenEval~\cite{geneval} $\uparrow$
& DPG-Bench~\cite{dpgbench} $\uparrow$
& OneIG-Bench EN~\cite{oneigbench} $\uparrow$ \\
\midrule

FLUX.2-klein-base-9B~\cite{flux2}
& 42, 123, 2026
& $0.831 \pm 0.007$
& $85.41 \pm 0.19$
& $0.547 \pm 0.006$ \\

SFT
& 42, 123, 2026
& $0.830 \pm 0.006$
& $85.47 \pm 0.18$
& $0.544 \pm 0.007$ \\

Vanilla DPO~\cite{diffusiondpo}
& 42, 123, 2026
& $0.833 \pm 0.007$
& $85.47 \pm 0.21$
& $0.549 \pm 0.007$ \\

BiDPO~\cite{bidpo}
& 42, 123, 2026
& $0.840 \pm 0.008$
& $85.72 \pm 0.22$
& $0.545 \pm 0.008$ \\

\textbf{RePair}
& 42, 123, 2026
& $\boldsymbol{0.873 \pm 0.006}$
& $\boldsymbol{86.36 \pm 0.15}$
& $\boldsymbol{0.577 \pm 0.008}$  \\

\bottomrule
\end{tabular}%
}
\end{table}

\subsection{Additional results on weaker backbone}
\label{sec:sdxl_results}
To further investigate how base-model capability affects the effectiveness of \modelname, we conduct additional experiments using the weaker SDXL backbone. 
As shown in Table~\ref{tab:sdxl_results}, \modelname achieves the best performance on both benchmarks, improving over the base model by 0.12 on GenEval and 6.76 points on DPG-Bench. 
Notably, these gains are substantially larger than those observed on FLUX.2-klein-base-9B (0.04 and 0.88, respectively), suggesting that \modelname provides even greater benefits when applied to weaker base models. 
It also consistently outperforms BiDPO, with gains of 0.03 on GenEval and 1.30 points on DPG-Bench.

\begin{table}[htbp]
\centering
\caption{\textbf{Comparison of preference optimization methods on the weaker SDXL backbone.}}
\label{tab:sdxl_results}

\resizebox{0.98\columnwidth}{!}{%
\begin{tabular}{lcc}
\toprule
Method
& GenEval $\uparrow$
& DPG-Bench $\uparrow$ \\
\midrule
SDXL~\cite{sdxl} (Base)
& 0.53 & 73.38 \\

SFT
& 0.52 & 73.57 \\

Vanilla DPO~\cite{diffusiondpo}
& 0.55 & 75.13 \\

BiDPO~\cite{bidpo}
& 0.62 & 78.84 \\

\textbf{RePair}
& \textbf{0.65}
& \textbf{80.14} \\
\bottomrule
\end{tabular}%
}
\end{table}

\subsection{Comparison with RL-Based and Training-Free Methods}
\label{sec:rl_steering_comparison}
We further compare \modelname with representative approaches from alternative optimization paradigms, including the region-aware RL post-training method BoxFlow-GRPO~\cite{boxflowgrpo} and the training-free inference-time steering method RewardFlow~\cite{rewardflow2026}.
As shown in Table~\ref{tab:rl_steering_comparison}, \modelname outperforms both methods across all three benchmarks. 
Notably, while these approaches yield limited or inconsistent improvements over the base model, \modelname achieves consistent gains, highlighting the effectiveness of directly optimizing mined multi-directional regional preferences.
We follow the default configurations specified in the original papers for both BoxFlow-GRPO and RewardFlow.
\begin{table}[htbp]
\centering
\caption{\textbf{Comparison with RL-based post-training and inference-time steering methods on FLUX.2-klein-base-9B.}}
\label{tab:rl_steering_comparison}

\resizebox{0.98\columnwidth}{!}{%
\begin{tabular}{lccc}
\toprule
Method
& GenEval $\uparrow$
& DPG-Bench $\uparrow$
& OneIG-Bench (EN) $\uparrow$ \\
\midrule
FLUX.2-klein-base-9B~\cite{flux2} (Base)
& 0.83 & 85.41 & 0.547 \\

BoxFlow-GRPO~\cite{boxflowgrpo} (\textit{region-aware GRPO})
& 0.82 & 85.40 & 0.551 \\

RewardFlow~\cite{rewardflow2026} (\textit{inference-time})
& 0.82 & 86.01 & 0.550 \\

\textbf{RePair (Ours)}
& \textbf{0.87}
& \textbf{86.29}
& \textbf{0.576} \\
\bottomrule
\end{tabular}%
}
\end{table}


\section{Analysis of Regional Preference Decomposition}
\label{AppendB}
We analyze how image-level and regional preference objectives differ in their optimization behavior when different regions within the same image pair have heterogeneous preference directions.
Specifically, when the image-level preference direction disagrees with the preference direction of a local region, image-level supervision introduces a self-gradient component determined by the global label rather than the local preference label.

Let $\theta$ denote the model parameters and let
$\Delta_k(\theta)$ be the regional preference margin induced by $\theta$.
For each region $k$, define the gradient vector
\begin{equation}
    g_k=\nabla_\theta \Delta_k(\theta)\in\mathbb{R}^{d}.
\end{equation}
We further define the gradient interaction matrix:
\begin{equation}
    G_{ik}
    =
    \langle g_i,g_k\rangle
    =
    \nabla_\theta\Delta_i(\theta)^{\top}
    \nabla_\theta\Delta_k(\theta).
    \label{eq:gradient_interaction}
\end{equation}
We assume positive aggregation weights $\alpha_k>0$ and regional weights $w_k>0$, with $\eta>0$ and $\beta>0$. For the analyzed region $i$, we consider the non-degenerate case $g_i\neq 0$, such that $G_{ii}=\|g_i\|^2>0$.
The diagonal term $G_{ii}=\|g_i\|^2>0$ measures the sensitivity of region $i$ to its own update direction, while the off-diagonal terms characterize interactions between regions induced by shared model parameters. Unlike analyses that assume independent regions, we do not
require $G_{ik}=0$ for $i\neq k$.

We compare two preference objectives.
The image-level objective is defined as
\begin{equation}
    \mathcal{L}_{\mathrm{img}}(\theta)
    =
    \ell
    \left(
    y_{\mathrm{img}}
    \sum_{k=1}^{K}\alpha_k\Delta_k(\theta)
    \right),
\end{equation}
where
$y_{\mathrm{img}}\in\{+1,-1\}$ denotes the global preference direction and
$\ell(t)=-\log\sigma(\beta t)$ is the DPO-style loss satisfying
$\ell'(t)<0$.

The regional preference objective is
\begin{equation}
    \mathcal{L}_{\mathrm{reg}}(\theta)
    =
    \sum_{k=1}^{K}
    w_k
    \ell
    \left(
    y_k\Delta_k(\theta)
    \right),
\end{equation}
where each region is optimized according to its own preference direction.

Both objectives follow gradient flow:
\begin{equation}
    \dot{\theta}
    =
    -\eta\nabla_\theta\mathcal{L}.
\end{equation}
The instantaneous change of the regional preference margin is
\begin{equation}
    \dot{\Delta}_i
    =
    \langle g_i,\dot{\theta}\rangle
    =
    -\eta
    \langle g_i,\nabla_\theta\mathcal{L}\rangle .
\end{equation}

\begin{proposition}[Preference-direction of self-gradient components]
Let $y_{\mathrm{img}}\in\{+1,-1\}$ be the image-level preference direction.
For a region $i$ whose regional preference direction disagrees with the global
one,
\begin{equation}
    y_i=-y_{\mathrm{img}},
\end{equation}
the self-gradient components induced by image-level and regional objectives
follow different preference directions.

For image-level supervision, let
\begin{equation}
    m_{\mathrm{img}}
    =
    \sum_k\alpha_k\Delta_k .
\end{equation}
The margin update can be decomposed as
\begin{equation}
    \dot{\Delta}_i^{\mathrm{img}}
    =
    S_i^{\mathrm{img}}
    +
    C_i^{\mathrm{img}},
\end{equation}
where
\begin{equation}
    S_i^{\mathrm{img}}
    =
    -\eta
    \ell'(y_{\mathrm{img}}m_{\mathrm{img}})
    y_{\mathrm{img}}
    \alpha_iG_{ii},
\end{equation}
and
\begin{equation}
    C_i^{\mathrm{img}}
    =
    -\eta
    \ell'(y_{\mathrm{img}}m_{\mathrm{img}})
    y_{\mathrm{img}}
    \sum_{k\neq i}\alpha_kG_{ik}.
\end{equation}

Because
\begin{equation}
    -\eta
    \ell'(y_{\mathrm{img}}m_{\mathrm{img}})
    \alpha_iG_{ii}
    >0,
\end{equation}
the self term satisfies
\begin{equation}
    \operatorname{sign}
    (S_i^{\mathrm{img}})
    =
    y_{\mathrm{img}} .
\end{equation}
Therefore, when
\begin{equation}
    |S_i^{\mathrm{img}}|
    >
    |C_i^{\mathrm{img}}|,
    \label{eq:self_dominance_img}
\end{equation}
the overall update follows the global preference direction and becomes
inconsistent with the local regional preference.

For regional supervision, the corresponding decomposition is
\begin{equation}
    \dot{\Delta}_i^{\mathrm{reg}}
    =
    S_i^{\mathrm{reg}}
    +
    C_i^{\mathrm{reg}},
\end{equation}
where
\begin{equation}
    S_i^{\mathrm{reg}}
    =
    -\eta
    w_i
    \ell'(y_i\Delta_i)
    y_iG_{ii},
\end{equation}
and
\begin{equation}
    C_i^{\mathrm{reg}}
    =
    -\eta
    \sum_{k\neq i}
    w_k
    \ell'(y_k\Delta_k)
    y_kG_{ik}.
\end{equation}

Similarly,
\begin{equation}
    -\eta
    w_i
    \ell'(y_i\Delta_i)
    G_{ii}
    >0,
\end{equation}
which gives
\begin{equation}
    \operatorname{sign}
    (S_i^{\mathrm{reg}})
    =
    y_i .
\end{equation}
Hence, when
\begin{equation}
    |S_i^{\mathrm{reg}}|
    >
    |C_i^{\mathrm{reg}}|,
    \label{eq:self_dominance_reg}
\end{equation}
the regional update remains consistent with its own preference direction.
\end{proposition}

\begin{proof}
For the image-level objective, applying the chain rule gives
\begin{equation}
    \nabla_\theta\mathcal{L}_{\mathrm{img}}
    =
    \ell'(y_{\mathrm{img}}m_{\mathrm{img}})
    y_{\mathrm{img}}
    \sum_{k=1}^{K}
    \alpha_k g_k .
\end{equation}

Taking the inner product with $g_i$:
\begin{align}
    \langle g_i,
    \nabla_\theta\mathcal{L}_{\mathrm{img}}
    \rangle
    &=
    \ell'(y_{\mathrm{img}}m_{\mathrm{img}})
    y_{\mathrm{img}}
    \sum_k\alpha_kG_{ik}
    \\
    &=
    \ell'(y_{\mathrm{img}}m_{\mathrm{img}})
    y_{\mathrm{img}}
    \alpha_iG_{ii}
    \\
    &\quad+
    \ell'(y_{\mathrm{img}}m_{\mathrm{img}})
    y_{\mathrm{img}}
    \sum_{k\neq i}
    \alpha_kG_{ik}.
\end{align}

Since
\[
\dot{\Delta}_i^{\mathrm{img}}
=
-\eta
\langle g_i,
\nabla_\theta\mathcal{L}_{\mathrm{img}}
\rangle,
\]
the two terms correspond to
$S_i^{\mathrm{img}}$ and
$C_i^{\mathrm{img}}$.

Because
$\ell'(t)<0$
for all $t$ and
$G_{ii}>0$,
we have
\[
-\eta
\ell'(y_{\mathrm{img}}m_{\mathrm{img}})
\alpha_iG_{ii}>0.
\]
Therefore,
\[
\operatorname{sign}
(S_i^{\mathrm{img}})
=
y_{\mathrm{img}}.
\]
When
$y_i=-y_{\mathrm{img}}$,
the image-level self-gradient component is inconsistent with the local
preference direction.

This conclusion does not require
$m_{\mathrm{img}}\neq0$,
because
\[
\ell'(0)=-\beta/2<0.
\]

For the regional objective,
\begin{equation}
    \nabla_\theta\mathcal{L}_{\mathrm{reg}}
    =
    \sum_{k=1}^{K}
    w_k
    \ell'(y_k\Delta_k)
    y_k g_k .
\end{equation}

Taking the inner product with $g_i$ gives
\begin{align}
    \langle g_i,
    \nabla_\theta\mathcal{L}_{\mathrm{reg}}
    \rangle
    &=
    w_i
    \ell'(y_i\Delta_i)
    y_iG_{ii}
    \\
    &+
    \sum_{k\neq i}
    w_k
    \ell'(y_k\Delta_k)
    y_kG_{ik}.
\end{align}

Therefore,
\begin{equation}
    \dot{\Delta}_i^{\mathrm{reg}}
    =
    -\eta
    w_i
    \ell'(y_i\Delta_i)
    y_iG_{ii}
    -
    \eta
    \sum_{k\neq i}
    w_k
    \ell'(y_k\Delta_k)
    y_kG_{ik}.
\end{equation}

The first term corresponds to
$S_i^{\mathrm{reg}}$.
Because
\[
-\eta
w_i
\ell'(y_i\Delta_i)
G_{ii}>0,
\]
its sign is determined by $y_i$.
Therefore, the regional self-gradient component is aligned with the local
preference direction.
\end{proof}

\paragraph{Discussion of gradient interactions.}
The proposition does not require independent regional parameters or orthogonal gradients. Interactions between regions are explicitly captured by the
off-diagonal terms $G_{ik}$.
The dominance conditions for image-level and regional objectives involve different cross-region terms. The image-level cross term is uniformly modulated by the global preference direction $y_{\mathrm{img}}$, whereas the regional cross term is determined by the individual regional directions $y_k$.
The key distinction between the two objectives lies in the self-gradient component:
image-level supervision injects a self-gradient component whose sign is determined by $y_{\mathrm{img}}$, regardless of the local label $y_i$.
In contrast, regional supervision assigns each region a self-gradient component aligned with its own preference direction $y_i$.
Although cross-region interactions caused by shared parameters remain unavoidable, regional preference optimization preserves the correct local directional signal before these interactions are introduced.

\paragraph{Implication.}
Image-level preference can be viewed as a restricted case in which all regions share a consistent preference direction.
When regional preferences are heterogeneous, image-level scalarization compresses distinct semantic-spatial preference directions into a single global comparison.
The optimization analysis further shows that this compression also affects gradient signals:
image-level supervision injects a self-gradient component whose sign is determined by $y_{\mathrm{img}}$, regardless of the local preference label $y_i$.
In contrast, regional supervision preserves region-specific self-gradient directions through $y_i$.
By maintaining each verified relation as $(R_k,y_k)$, \modelname avoids compressing heterogeneous local preferences into a single global label and enables each semantic-spatial requirement to receive its own preference signal.


\section{Implementation Details}
\label{AppendC}

\subsection{Training Data and Configurations}
\label{sec:training_config}

\paragraph{Training Data and Baselines.}
We use FLUX.2-klein-base-9B~\cite{flux2}, Ideogram~4~\cite{ideogram4}, and SDXL~\cite{sdxl} as the base models.
For \modelname, we mine regional preference relations from imperfect stochastic generations, obtaining approximately 5K image pairs for each model.
Detailed statistics of the mined datasets are provided in Appendix~D.
For SFT, we select the best generation from each rollout and use GPT-Image2~\cite{gptimage2} to correct its remaining errors, obtaining refined training samples optimized with the standard flow-matching loss.
For Vanilla DPO, we use the exact same image pairs mined by \modelname and assign global preference labels based on regional correctness.
The image with more correctly rendered regions is preferred.
In case of a tie, we compare the sum of VLM-estimated error severities across incorrect regions and prefer the image with the lower total severity.
The resulting pairs are optimized using the standard Flow-DPO objective.
For BiDPO~\cite{bidpo}, we use the same FLUX.2-klein-base-9B backbone, matched adaptation capacity, and identical evaluation protocol.
Unlike \modelname, BiDPO relies on constructed image-caption preference pairs with regional annotations, whereas \modelname directly mines signed regional preferences from natural model rollouts.
We retain each method's native supervision, as enforcing identical training data would require additional annotation or data construction, introducing new assumptions.

For SDXL, we follow its default optimal training hyperparameters while keeping the LoRA configuration, including rank, scaling factor, and target modules, identical to that used for FLUX.2. We apply the same adaptation protocol to BiDPO across Ideogram~4 and SDXL as used for FLUX.2. For a fair comparison, all baselines use matched numbers of training instances or preference pairs with RePair, as appropriate.

\paragraph{Training Configurations.}
We fine-tune the attention and feed-forward projection layers of the denoising transformer using LoRA with rank $r=32$ and scaling factor $\alpha=32$, while keeping all original model parameters frozen, including the text encoder and VAE.
All models are optimized with AdamW using a learning rate of $10^{-5}$, $(\beta_1,\beta_2)=(0.9,0.999)$, $\epsilon=10^{-8}$, and a weight decay of $0.01$.
The learning rate is linearly warmed up during the first five scheduler updates and then maintained at the base value.
We clip the gradient norm to $1.0$ and set the preference optimization coefficient $\beta$ to $100$.
Regional preference losses are uniformly averaged over all verified relations within each image pair, without auxiliary supervised fine-tuning or reference-preservation losses.

All models are trained for 10 epochs on four NVIDIA H200 GPUs using BF16 precision and gradient checkpointing.
Each GPU processes one preference pair per iteration, yielding an effective batch size of four without gradient accumulation.
The maximum training resolution is $1024^2$ pixels, and we use a fixed random seed of 42.

We follow the default flow-matching scheduler, uniformly sampling timestep indices from 1,000 scheduler steps and applying the scheduler-defined weighting $w(t)$.
The two images in each preference pair share the same timestep and noise realization.
The soft regional mask is constructed by projecting each verified bounding box onto the spatial token grid, assigning unit weight inside the box and applying dilation and Gaussian smoothing around its boundary.

\subsection{Regional Preference Mining Details}
\label{sec:mining_details}

We construct regional preference data by extracting reliable semantic-spatial preference relations from multiple stochastic generations of the same prompt.
Different from conventional preference construction that assigns a single global winner to each image pair, our mining process identifies localized differences between imperfect generations and preserves only those regions with
consistent and verifiable preference directions.
The process consists of candidate generation, regional failure discovery, pair construction, preference verification, and consistency filtering.

\paragraph{Candidate Generation.}
For each prompt, we generate ten candidate images at a resolution of $1024\times1024$ using the corresponding base model. 
To improve the comparability among candidates while maintaining stochastic diversity, we use correlated initialization during sampling.
Specifically, candidates share a common noise component while retaining independent perturbations, with a correlation coefficient $\rho=0.95$. 
The first candidate directly uses the anchor noise.
This strategy reduces irrelevant global variations and encourages candidate differences to concentrate on local generation behaviors.
The sampling configurations of different base models are summarized in Table~\ref{tab:generation_config}.

\begin{table}[t]
\centering
\caption{Candidate generation configurations.}
\label{tab:generation_config}

\resizebox{0.98\columnwidth}{!}{%
\begin{tabular}{lcc}
\toprule
Model & Sampling Steps & Guidance Scale \\
\midrule
FLUX.2-klein-base-9B & 50 & 4.0 \\
Ideogram 4 & 48 & 7.0 (first 45 steps), 3.0 (last 3 steps) \\
\bottomrule
\end{tabular}%
}
\end{table}

\paragraph{Regional Failure Discovery.}
Each generated candidate is independently analyzed by a vision-language model given the prompt, semantic target descriptions, and the generated image.
The model identifies localized generation failures and returns the corresponding bounding boxes, failure categories, severity scores, and confidence scores.
Multiple errors associated with the same physical region are merged into a single regional record.
To ensure reliable regional supervision, we discard unreliable detections and retain only regions with detection confidence above $0.75$ and failure severity
above $0.50$. 
Missing detections are treated as unknown cases rather than
positive evidence that the corresponding region is correct.

\paragraph{Regional Matching and Pair Construction.}
For each prompt, we enumerate candidate pairs and identify comparable failure regions between two generations.
Region correspondence is established through greedy one-to-one matching based on spatial and semantic compatibility. Direct matching requires an IoU above $0.80$.
For regions associated with the same semantic target, we additionally allow center-distance matching when the distance is within half of the smaller bounding-box diagonal.
To avoid introducing ambiguous comparisons, matched regions are further filtered according to scale consistency, failure difference, spatial constraints, and region overlap. 
The regional matching and overlap filtering criteria are summarized in Table~\ref{tab:region_matching}.

\begin{table}[t]
\centering
\caption{Regional matching and filtering criteria.}
\label{tab:region_matching}

\begin{tabular*}{\columnwidth}{@{\extracolsep{\fill}}lc@{}}
\toprule
Criterion & Threshold \\
\midrule
Outside-region consistency & $\ge 0.70$ \\
Region matching IoU & $\geq 0.80$ \\
Matched region area ratio & $\leq 3$ \\
Comparison box expansion & $\leq 1.5\times$ \\
Failure burden difference & $\geq 0.40$ \\
Region area ratio & $0.1\%\sim45\%$ \\
Total selected region area & $\leq 80\%$ \\
Same-direction region overlap & $\leq 0.05$ IoU \\
Opposite-direction region overlap & 0 \\
\bottomrule
\end{tabular*}
\end{table}

\paragraph{Regional Preference Verification.}
Each candidate pair is further verified by an independent verification pass using the same VLM. 
The verifier receives the two complete images and coordinate-aligned regional crops, while the provisional preference direction, failure severity, and previous analysis results are hidden.
This prevents the final preference decision from being directly determined by the initial failure mining stage.
A regional relation is retained only when the verification confidence exceeds $0.85$ and the absolute quality-score difference exceeds $0.25$.
When both candidates contain failures in the same region, a stricter quality difference threshold of $0.40$ is applied. For counting-related failures, we additionally require explicit instance localization consistent with the reported counts and a count confidence above $0.90$. 
Ambiguous regions, tied comparisons, and inconsistent preference directions are removed individually, after which the final regional preference relations are recomputed.

\paragraph{Outside-Region Consistency Filtering.}
To ensure that the mined preference relations mainly reflect regional differences rather than unrelated global changes, we further evaluate outside-region consistency using DINOv2-Base~\cite{oquab2024dinov2learningrobustvisual} patch features.
The similarity is computed as the average cosine similarity between spatially corresponding patches outside all selected preference regions, and we retain pairs with an outside-region consistency score of at least $0.7$.
For structured Ideogram 4 prompts, requested target regions are additionally excluded from this comparison.
Bounding boxes are padded by eight units in the normalized $[0,1000]$ coordinate system, and samples with insufficient
remaining background regions are discarded.
The outside-region consistency score is applied after preference verification during final dataset construction and is not used for pair ranking or VLM decision making. After the complete mining and filtering procedure, we obtain
approximately 5K regional preference pairs for each base model, as summarized in Table~\ref{tab:dataset_statistics}.

\begin{table}[t]
\centering
\caption{Statistics of the mined regional preference datasets.}
\label{tab:dataset_statistics}

\resizebox{0.98\columnwidth}{!}{%
\begin{tabular}{lcc}
\toprule
Dataset & Base Model & Preference Pairs \\
\midrule
RePair-FLUX & FLUX.2-klein-base-9B & 5,025 \\
RePair-Ideogram & Ideogram 4 & 4,887 \\
\bottomrule
\end{tabular}%
}
\end{table}

\begin{figure*}[htbp]
    \centering
    \includegraphics[width=\textwidth]{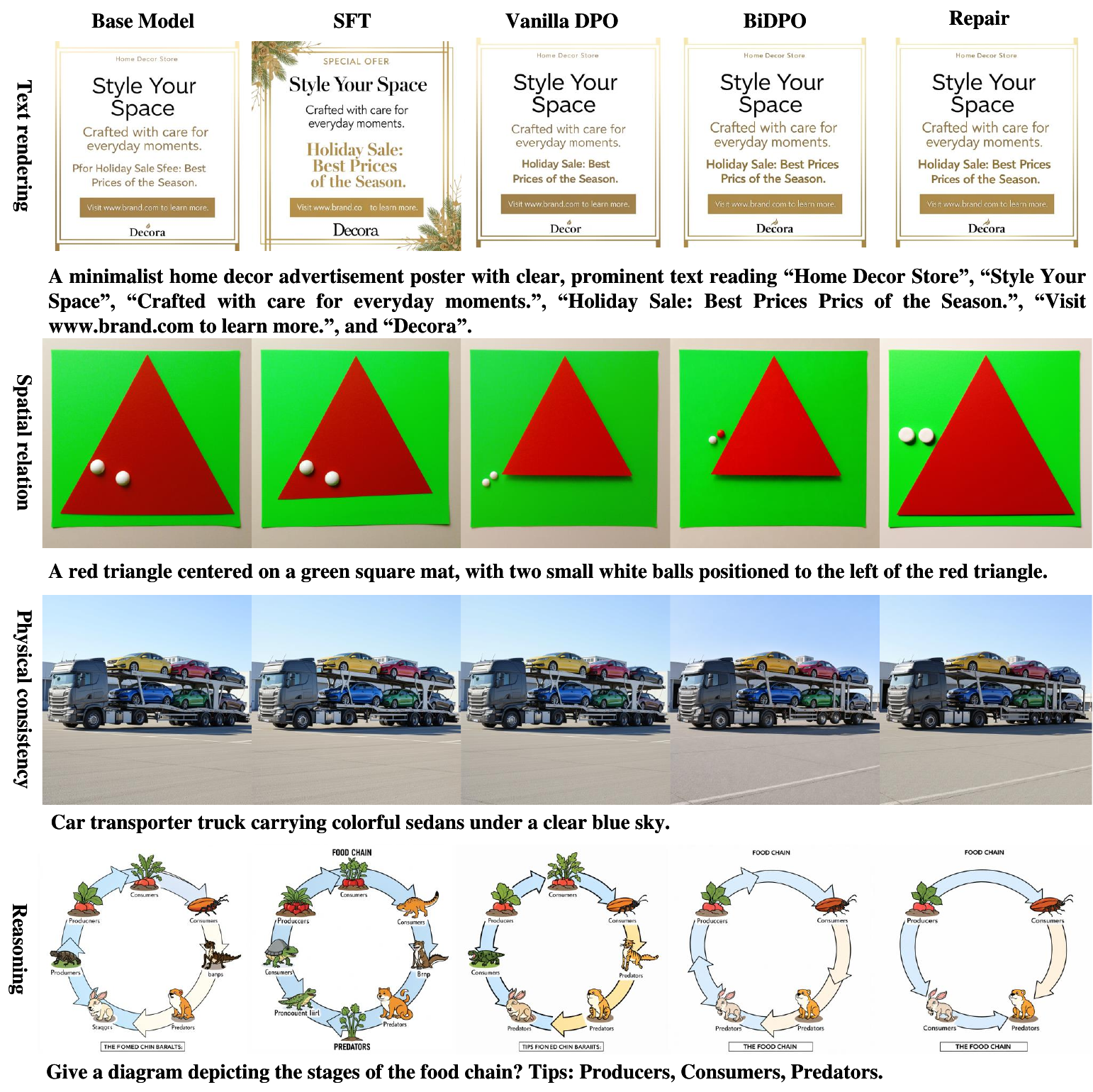}
    \vspace{-5mm}
    \caption{\textbf{Additional qualitative examples on FLUX.2-klein-base-9B.}
    The examples cover text rendering, spatial relation, physical consistency, and reasoning.}
    \label{fig:more_quan2}
\end{figure*}
\begin{figure*}[htbp]
    \centering
    \includegraphics[width=\textwidth]{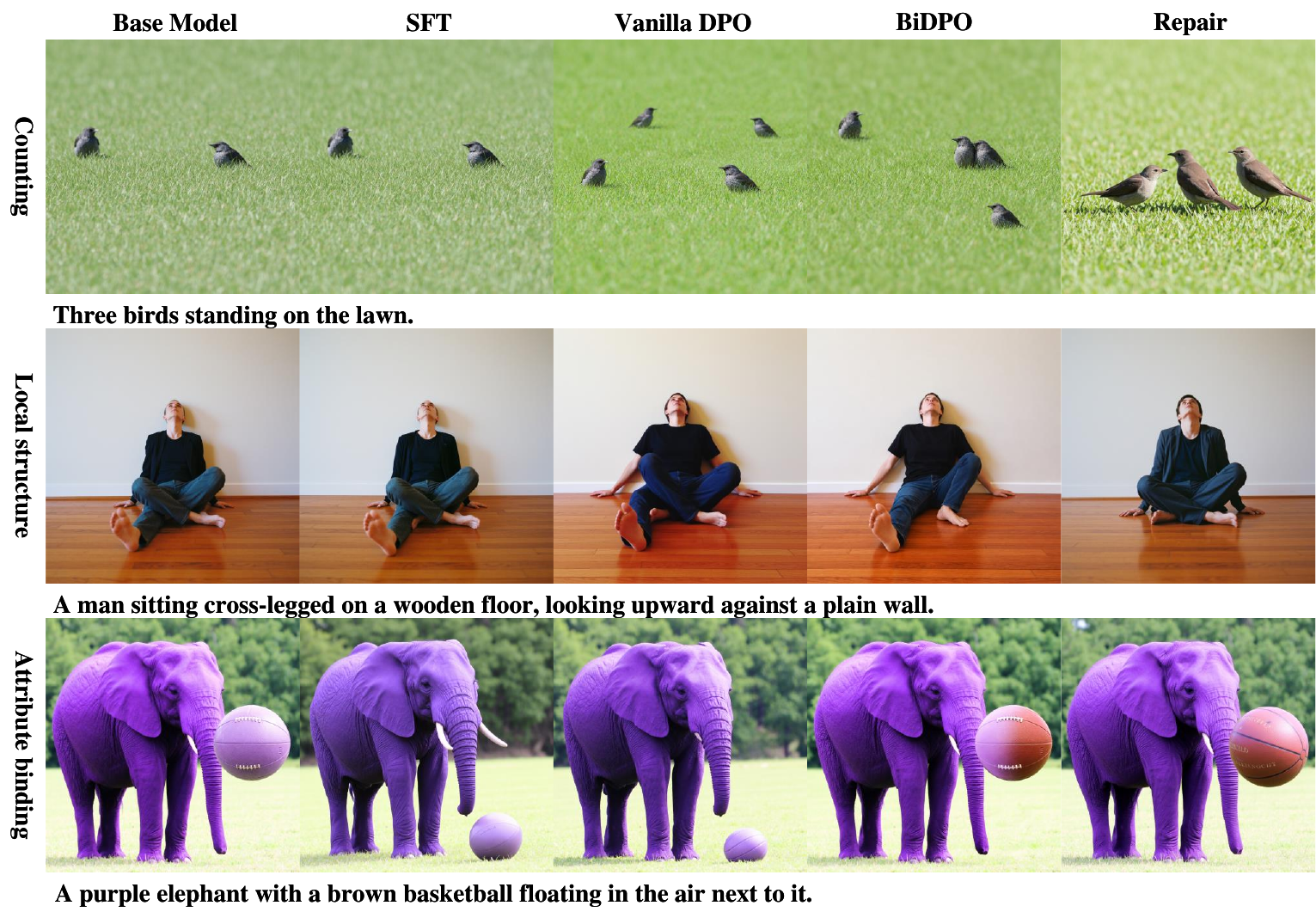}
    \vspace{-5mm}
    \caption{\textbf{Additional qualitative examples on FLUX.2-klein-base-9B.}
    The examples highlight improvements on counting, local structure, and attribute binding.}
    \label{fig:more_quan1}
\end{figure*}
\begin{figure*}[htbp]
    \centering
    \includegraphics[width=\textwidth]{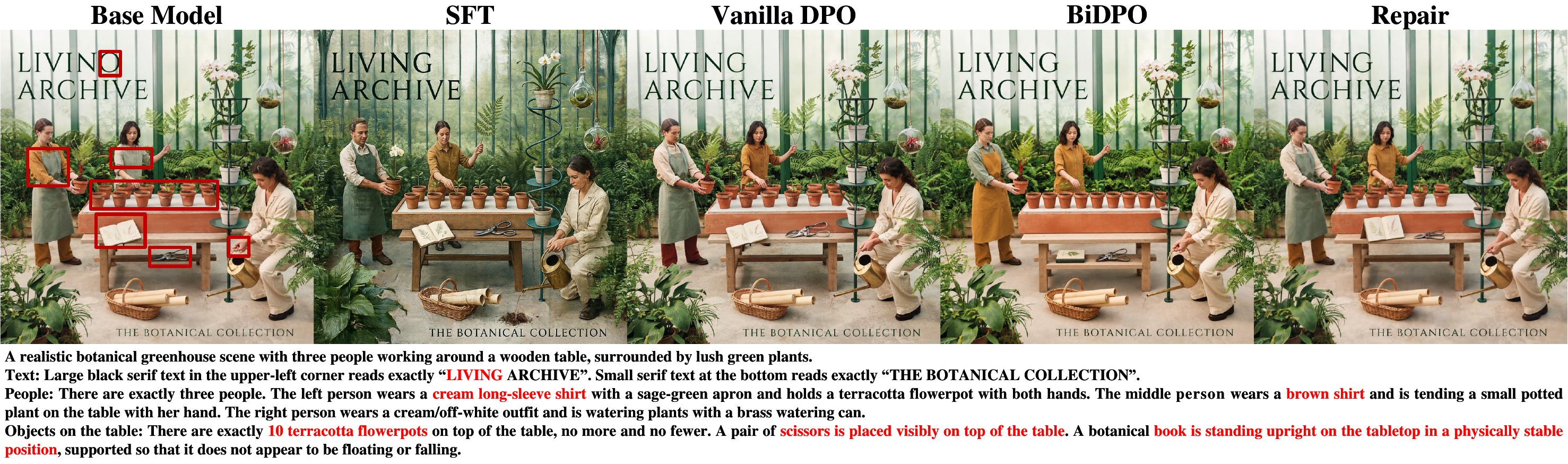}
    \vspace{-5mm}
    \caption{\textbf{Additional qualitative examples on Ideogram 4.}
    This example simultaneously covers six categories of localized errors, including text rendering, local structure, attribute binding, counting, spatial relation, and physical consistency.}
    \label{fig:more_quan3}
\end{figure*}
\subsection{Ablation Details}
\label{sec:ablation_details}

We provide additional details of the ablation settings. 
For correlated candidate generation, we compare the default correlated initialization ($\rho=0.95$) with independent sampling ($\rho=0$), while keeping all other generation and
mining configurations unchanged.
For consistency verification, we remove the outside-region consistency filtering to evaluate its contribution to preference quality.
To construct a controlled unidirectional baseline, we transform the original multi-directional preference pairs using GPT-Image-2. 
For each pair, we identify the dominant preference direction and use the image-editing model to correct regions with conflicting preferences in the corresponding image.
Specifically, we provide the original image, the target region, and an editing instruction describing the local correction, while explicitly requiring the model to preserve all content outside the target region, including object identities, spatial layout, and visual appearance. 
This localized editing converts conflicting regional preferences into a consistent direction without intentionally altering the overall image composition.

We retain the original image-pair instances and regional annotations, ensuring matched numbers of image pairs and regional relations between the two variants. 
All edited pairs are re-verified using the same VLM to ensure the validity of the resulting unidirectional preferences.
We further evaluate the influence of regional preference density by comparing the default setting, which uses all verified regional relations, witha single-region variant that randomly selects one verified region from each preference pair.


\section{Regional Preference Statistics}
\label{AppendD}

We provide additional statistics of the mined regional preference datasets.
The analysis focuses on the distribution of regional preference structures, including the number of verified preference regions per image pair and the proportion of multi-directional preference relations.

\begin{figure}[t]
    \centering
    \includegraphics[width=\linewidth]{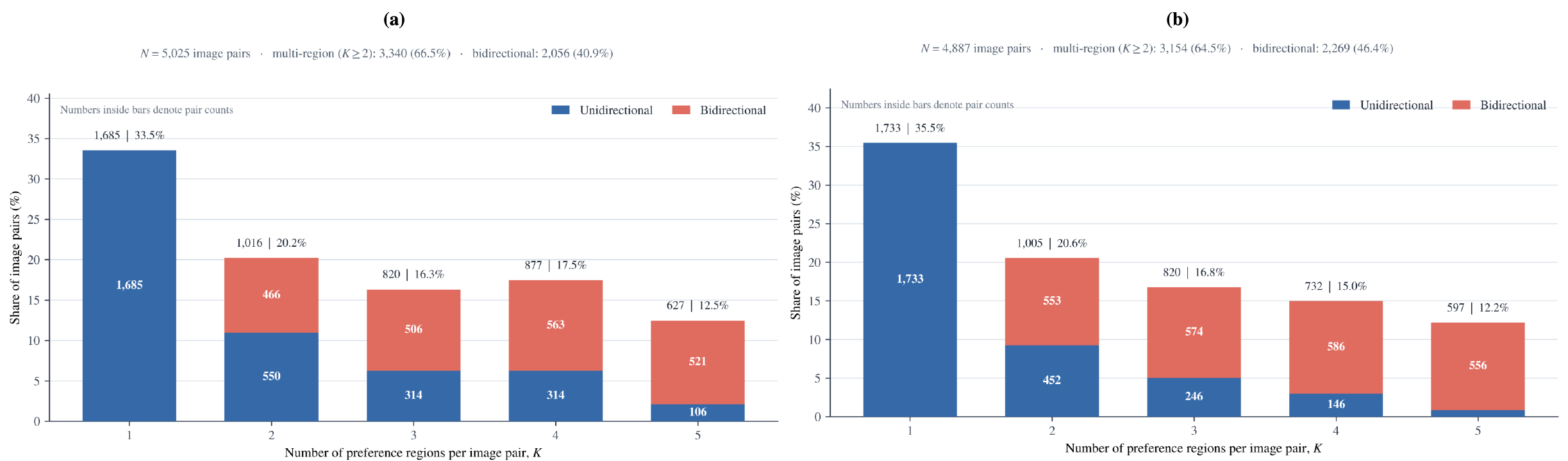}
    \caption{\textbf{Statistics of mined regional preferences.} (a) Data statistics for RePair on FLUX.2-klein-base-9B. (b) Data statistics for RePair on Ideogram4.}
    \label{fig:preference_stats}
\end{figure}

\subsection{Dataset Overview}
\label{sec:dataset_overview}

Our mining pipeline produces two regional preference datasets based on FLUX.2-klein-base-9B and Ideogram 4. 
Each dataset contains approximately 5K verified image pairs, where each pair is associated with one or more
localized preference relations. 
Specifically, RePair-FLUX contains 5,025 preference pairs, while RePair-Ideogram contains 4,887 preference pairs.

Each image pair is generated from the same prompt and mined from multiple stochastic candidates produced by the corresponding base model.
After candidate generation, regional failure discovery, pairwise verification, and consistency filtering, only reliable semantic-spatial preference relations are retained.
The final datasets contain both single-region and multi-region preference pairs, enabling the model to learn from diverse local generation successes and failures.

\subsection{Preference Structure Distribution}
\label{sec:preference_distribution}

Figure~\ref{fig:preference_stats} illustrates the distribution of regional preference structures in the mined training sets.
We categorize each image pair according to the number of verified preference regions $K$ and whether the regions share the same preference direction.
For FLUX.2-klein-base-9B, 3,340 pairs (66.5\%) contain multiple preference regions ($K\geq2$), and 2,056 pairs (40.9\%) exhibit bidirectional regional preferences, where different regions within the same image pair prefer different candidates. 
Similarly, the Ideogram 4 dataset contains 3,154 multi-region pairs (64.5\%) and 2,269 bidirectional pairs (46.4\%).

The existence of a large proportion of bidirectional preference structures demonstrates that image-level preference labels cannot fully describe the local quality differences within a generated image pair. In particular, many pairs contain regions where one candidate is preferred for one semantic requirement while the other candidate is preferred for another. 
These statistics motivate the regional preference formulation adopted by \modelname, which preserves each verified local relation instead of collapsing them into a single global preference label.


\section{Additional Qualitative Examples}
\label{AppendE}

We provide additional qualitative comparisons to further illustrate the behavior of \modelname across diverse localized generation errors. Figures~\ref{fig:more_quan2} and~\ref{fig:more_quan1} present examples on FLUX.2-klein-base-9B, covering counting, local structure, attribute binding, text rendering, spatial relations, physical consistency, and reasoning, while Fig.~\ref{fig:more_quan3} shows a challenging Ideogram~4 example containing multiple error types within a single generation. Across these cases, \modelname more consistently satisfies localized semantic constraints while preserving the overall composition.


\section{Limitations and Future Work}
\label{AppendF}

\modelname is primarily designed for localized generation errors and is therefore less advantageous when the failure is inherently global.
When the affected region spans most of the image, regional preference optimization provides limited additional structure and effectively reduces to image-level preference learning. 
In addition, although our human validation and multi-VLM experiments show that current strong VLMs can reliably identify and compare localized generation differences, the offline annotation, verification, and filtering stages still introduce additional computational and inference cost during data construction. 
Future work could explore adaptive combinations of regional and global supervision according to the spatial scope of each failure, as well as more efficient preference mining pipelines that reduce annotation overhead while preserving supervision quality.

\end{document}